\documentclass[a4paper,fleqn]{cas-sc}

\usepackage[numbers]{natbib}

\usepackage{booktabs}
\usepackage{multirow}
\usepackage{float}
\usepackage{xcolor}

\def\tsc#1{\csdef{#1}{\textsc{\lowercase{#1}}\xspace}}
\tsc{WGM}
\tsc{QE}
\tsc{EP}
\tsc{PMS}
\tsc{BEC}
\tsc{DE}

\begin{document}
\let\WriteBookmarks\relax
\def\floatpagepagefraction{1}
\def\textpagefraction{.001}

\shorttitle{Domain Adaptation and Uncertainty-Aware Damage Detection}

\shortauthors{Dubey et~al.}

\title [mode = title]{Domain Adaptation and Uncertainty-Aware Damage Localization and Severity Estimation of Structures}                      




%
\author[1]{Ayush Dubey}[type=editor,
                        orcid=0009-0004-4906-4686]



\ead{ayushd21@iitk.ac.in}


\credit{Conceptualization of this study, Formal Analysis, Methodology, Software, Validation, Writing - Original draft preparation}

\affiliation[1]{organization={Department of Civil Engineering},
    addressline={Indian Institute of Technology}, 
    city={Kanpur},
    postcode={UP-208016}, 
    country={India}}

\author[1]{Suparno Mukhopadhyay}[%
   ]
\ead{suparno@iitk.ac.in}
\cormark[1]

\credit{Conceptualization of this study, Methodology, Resources, Supervision, Writing - review and editing}

\cortext[cor1]{Corresponding author}




\begin{abstract}
Structural health monitoring and damage detection often suffer from the limited availability of labeled damage data, while in many practical applications only baseline-state (considered "healthy") measurements are available from real structures. Finite element models provide a promising alternative for generating labeled damage data; however, a significant distribution mismatch exists between numerical models and real structures due to modeling errors and varying operational and environmental conditions. Conventional domain adaptation techniques applied in this baseline-only target domain may indiscriminately align source and target features, thereby degrading damage-sensitive representations. This paper proposes a Partial Domain Separation Network for damage detection, localization, and severity estimation by transferring damage-related knowledge from a labeled numerical source domain, obtained using the finite element model, to a target domain that contains only baseline samples during training. The framework aims to learn shared and domain-specific representations and performs domain alignment only between baseline source and target samples using Multiple Kernel Maximum Mean Discrepancy (MK-MMD). The shared representations are subsequently used for damage localization and severity estimation through heteroscedastic Gaussian regression, while an ensemble-based approach is employed to enhance prediction robustness and quantify predictive uncertainty. The framework is first evaluated on a numerical model of a simply supported bridge subjected to moving traffic loads under variations in temperature, boundary conditions, material and geometric properties, road roughness, and vehicle characteristics. The results consistently demonstrate high precision, recall, and F1-scores for damage localization, while the predicted damage severity remains within the associated uncertainty bounds. It is further validated using a laboratory-scale reinforced concrete (RC) frame subjected to ground motions with progressively increasing peak ground acceleration. The framework also captures increased uncertainty when previously unseen structural effects are encountered during testing. Overall, the results demonstrate the capability of the proposed framework to transfer damage-sensitive knowledge from a labeled numerical source domain to a target domain without requiring labeled damaged samples during training.

\end{abstract}


\begin{highlights}

\item Domain adaptation of the FE model and actual structure using only baseline data 
\item Use of a partial domain separation network to remove domain-specific features
\item Mitigation of environmental and operational variability from the actual structure
\item Machine learning models for uncertainty-aware localization and severity estimation
\item Experimental validation using a series of shake table experiments on an RC frame

\end{highlights}


\maketitle

\section{Introduction}

Structural Health Monitoring (SHM) is primarily classified into two types: data-driven and model-based methods. The data-driven methodologies have been extensively used in a variety of applications in both unsupervised and supervised domains \cite{worden2007application, farrar2012structural, worden2004overview}. The unsupervised domain does not require any label for the data and learns the hidden representations or patterns, whereas the supervised domain requires that each input has a corresponding output or label. The unsupervised models are typically trained using a single structural state, usually the baseline (healthy) state, and any deviation from it is classified as an anomaly or damage. The primary advantage of unsupervised domain models in damage detection is that they require data from a single structural condition, typically the baseline condition, and they do not need the labelled data from multiple structural conditions. However, the model does not always give additional information about the damage in the structure, such as the location or severity of the damage. In contrast, supervised models can not only identify the presence of damage, but also provide further information about its location and severity. Supervised domain methods use labeled data for the baseline condition and various damaged conditions and develop a framework for damage detection \cite{cha2017deep, abdeljaber2017real, khodabandehlou2019vibration}. However, a major obstacle lies in the availability of labeled structurally damaged states to train the models. Such measurements are scarce and are generally unavailable for a wide range of structures. In addition, environmental variability and changes in operating conditions complicate damage identification by adding uncertainty, thereby making it difficult to distinguish changes caused by actual structural damage from those arising from the reference condition. 
A suitable alternative is to generate synthetic labeled damage data from a finite element (FE) model of the structure \cite{seventekidis2020structural, dang2021cloud}. These simulated damage states can then be used to train the machine learning models for structural damage detection and localization. The advantage of using an FE model for simulating damage labels is that a wide variety of datasets can be generated covering all the types of damage labels. However, discrepancies between the response of a well-calibrated numerical model and real structural responses may arise due to modeling inaccuracies or simplifications, environmental variability, and operational changes. Consequently, the resulting distribution shift or domain drift between the finite element data and real-world data can adversely affect the performance of the models when applied to the actual structure \cite{li2025cross, afa421e94a7b493684197e856cd3eb88}. This distribution shift between the FE simulation and real domains violates the fundamental assumption of conventional machine learning that the data for training and testing are identically distributed \cite{moreno2012unifying}. Thus, different strategies can be adopted to mitigate this drift using domain adaptation (DA) methods. 

Domain adaptation is a sub-category of transfer learning whose objective is to apply the model trained from one domain to apply to another domain. These strategies are broadly classified into two groups: adversarial alignment-based DA and non-adversarial alignment-based DA. Adversarial techniques seek to extract domain-independent representations by training the feature extractor to produce features that prevent a domain discriminator from reliably identifying whether the input originates from the source or target domain \cite{ganin2016domain}. The source domain is defined as the domain where labeled datasets are available for training and contains the transferable knowledge, whereas the target domain is defined as one where only an unlabeled dataset is available, and the knowledge is transferred. The domain discriminator is trained to differentiate the source domain features from the target domain features.
Adversarial domain adaptation techniques operate on the principle that a domain discriminator is used adversarially against a feature extractor to obtain feature representations that are invariant to the domain — i.e., features indistinguishable in terms of their originating domain. 
The use of Domain Adversarial Neural Network (DANN) has been explored to transfer knowledge from the simulated domain to the actual or real domain \cite{martakis2023fusing}. The DANN consists of a feature extractor, a domain classifier, and a task-specific classifier. The feature extractor, as the name suggests, extracts the features from both source and target domains, while the domain classifier aims to identify the domain to which it belongs. The adversarial training is then carried out by adding a gradient reversal layer between the domain classifier and the feature extractor which reverses the sign of gradients during backpropagation and tries to fool the domain classifier to learn domain-invariant features.
It is important to understand that the conventional DANN methods focus primarily on reducing the discrepancy in the distribution between the source and target domains while overlooking the alignment of class-specific features. This can result in misalignment of damage classes across domains and degrade the discriminative capability, leading to reduced accuracy in subsequent damage detection and localization. 
Li et al. \cite{li2023damage} utilized DANN for damage detection across bridges under varying environmental and operational properties, like temperature effects, boundary conditions, material error, road roughness effects, and measurement noise. Two limitations were observed: firstly, data from real bridges were required under damage conditions, which is difficult to obtain; secondly, the numerical model was subjected to similar loading as compared to the real structure, which may be difficult to model or may not be known. Li et al. \cite{li2025cross} used Partial Conditional Adversarial Domain Adaptation for cross-domain adaptation for bridge damage detection using a pseudo-label approach, assuming damaged data with some damage labels from the target domain were available, which may not always be available or may be mislabeled. The approach is also limited to identifying damage at a single location along the beam and may fail to detect damage occurring simultaneously at multiple locations. Ozdagli and Koutsoukos \cite{ozdagli2021domain} used DANN for structural fault detection and compared the performance of the method using a low-fidelity and a high-fidelity model as the source domain for the localization problem only. The low-fidelity model performs considerably worse on the target data than the high-fidelity model.  However, developing high-fidelity models requires substantial effort and computational resources, making them challenging to construct and computationally demanding to use.
Generative Adversarial Networks (GANs) have also been incorporated into domain adaptation frameworks for damage detection, employing an adversarial min–max optimization process between the generator and discriminator, but are often limited to only damage detection \cite{ge2024domain, luleci2023cyclegan, soleimani2023zero}. However, the adversarial techniques for domain adaptation suffer from stability issues, as the min-max game is difficult to balance \cite{salimans2016improved}. The results from the methods are dependent upon the learning rate, choice of optimizer, and weight of the adversarial loss, which introduces additional complexity in the training process and hyperparameter selection \cite{ganin2016domain}. The adversarial techniques are also prone to negative transfer, where features from different classes get mixed, and the domain adaptation problem collapses. The target domain may also be under varying operational conditions or environmental effects, which may further affect the adversarial learning.

Apart from adversarial techniques, Gardner et al. compared the Transfer Component Analysis (TCA), Joint Domain Adaptation (JDA), and Adaptation Regularization-based Transfer Learning (ARTL)  as domain adaptation strategies between a shear frame and beam for damage detection and the single-damage localization problem only \cite{gardner2020application}. The problem of severity and multiple-damage scenarios is not addressed, and the target data consists of damaged labels. Figueiredo et al. also used TCA for domain adaptation between the numerical model and a real bridge to match healthy features for different environmental conditions \cite{figueiredo2023transfer}. TCA was used to reduce the distance between the probability distribution of the source's numerical data and unlabeled target data. Only damage detection was carried out using Mahalanobis squared distance and Gaussian Mixture Model-based methods. Giglioni et al. used JDA along with normal condition alignment to perform damage detection using the KNN algorithm \cite{giglioni2024domain}. They proposed a domain adaptation framework for population-based SHM to transfer health-state labels from labeled data to an unlabeled target bridge.  However, it addressed only a limited number of damage cases, and the effects due to varying temperature were not removed.
Several works use statistical alignment and autoencoder-based techniques to transfer the features from one domain to another but are mostly focused on damage detection and localization to a single case without considering the effects of environment or operational characteristics\cite{tronci2023damage, heravi2026zero, xiong2024zero}.
Wang and Liu \cite{wang2020triplet} combined domain-level alignment using the Wasserstein distance and class-level alignment using triplet loss for domain adaptation. The triplet loss requires careful selection of positive and negative pairs and increases the complexity of the problem. Zhou and Lai \cite{zhou2024structural} used domain adaptation to train on labeled data from one environmental condition to learn domain-invariant features with DANN and generalize to unlabeled data from different conditions while also detecting damage using only partial damage classes in the target domain. It was observed that the framework is less effective if the domain gap is high. Poole et al. carried out the statistical alignment using normal-condition alignment (NCA) and normal-correlation alignment (NCORAL)  \cite{poole2023statistic}. It was employed to achieve the alignment between the lower-order statistical moments of the distribution under the assumption that the data follow a Gaussian distribution, which can serve as a precursor for domain adaptation where drift is high. 

\begin{figure}
\centering
\includegraphics[width=0.85\textwidth]{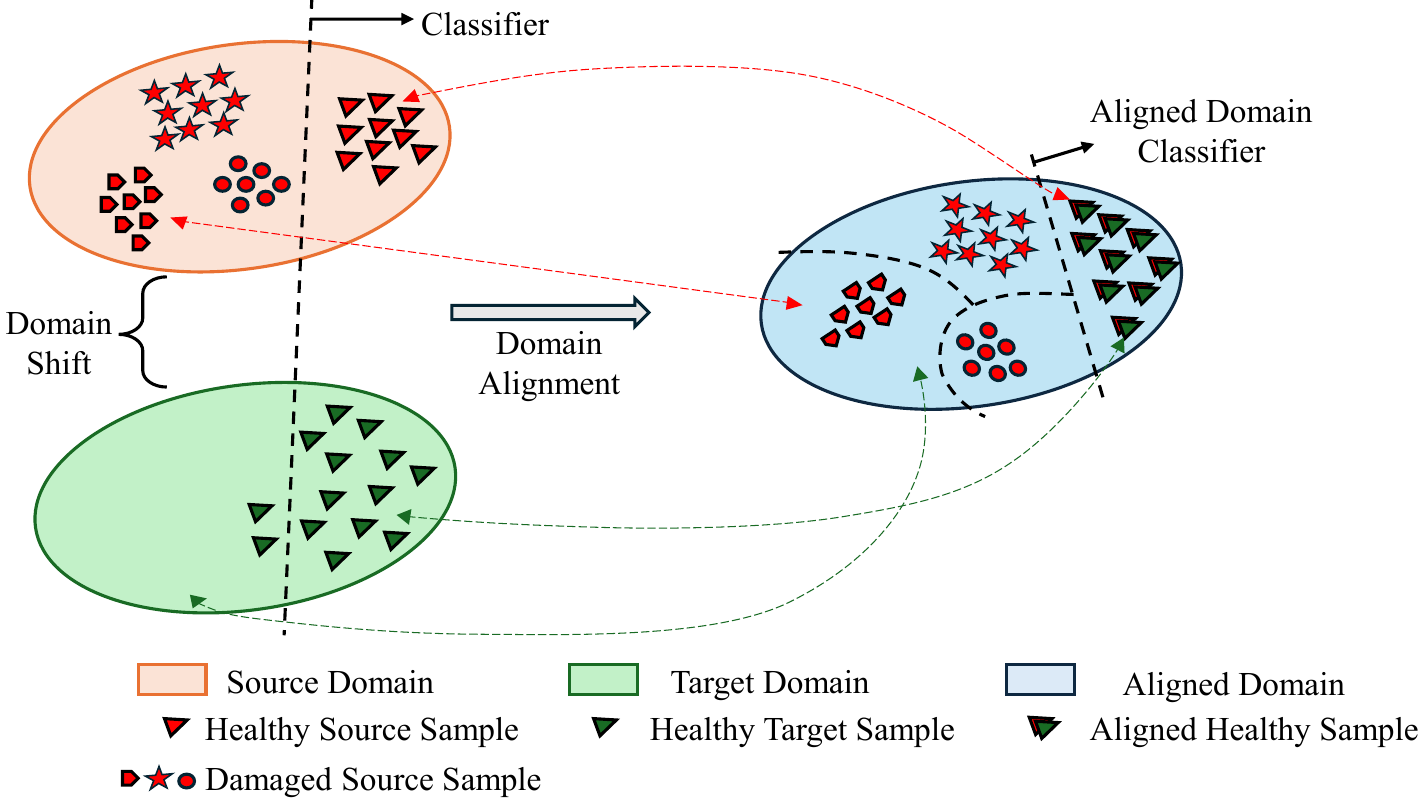}
\caption{Domain discrepancy and domain alignment procedure using baseline samples}
\label{fig:Domain_alignment_Theory}
\end{figure}

Domain adaptation techniques typically aim to map the source-domain features into a representation that is compatible with the target domain or learn features that are invariant to the domain and minimize the discrepancy. In contrast, the domain separation network (DSN) tries to learn the features unique to each domain, called the private features, and disentangles the domain-specific features from the invariant features (shared features) \cite{bousmalis2016domain}. The method uses a shared encoder between the two domains, while each domain also has a private encoder. The domain alignment between the shared features of the two domains is carried out adversarially or statistically (using Maximum Mean Discrepancy), and then classification is carried out. A common decoder is subsequently used to reconstruct the input features and compute the reconstruction loss between the input features and reconstructed features of the two domains. In the context of damage detection and structural health monitoring, it can be used to learn the source and target domains' private and shared features. The real structure represents a target domain where the domain-specific representations include effects due to environmental conditions and varying operational conditions, whereas the domain-invariant features represent the underlying physics of the system. Also, the labels for real structures are not known. Any other structure where labels are known can be used as the source domain, and shared and private features can be learned. Figure \ref{fig:Domain_alignment_Theory} represents the domain discrepancy and alignment schematic used in the domain adaptation process.

Existing domain adaptation approaches for damage detection often overlook the realistic assumption that the target domain (experimental or real domain) may not contain labeled samples for any damage classes during training. In structural health monitoring, acquiring experimental damage labels is expensive, time-consuming, and often impractical, making labeled damaged data in the target domain largely unavailable. In contrast, measurements corresponding to the baseline condition are generally available and can be collected under varying environmental and operational conditions. This mismatch between the fully labeled source domain and the sparsely labeled target domain poses a significant challenge for accurate cross-domain damage detection and localization. Direct domain alignment in the baseline-only target domain setting, where the experimental domain contains only baseline samples and the numerical domain contains both baseline and labeled damaged samples, can lead to class misalignment and negative transfer, which will lead to degraded performance for subsequent damage detection. The presence of varying environmental and operational characteristics also introduces uncertainty and may cause the baseline features from the target domain to differ from the baseline source domain and may even overlap with the damage data from the source domain, further degrading damage detection and localization. The combined effect of domain mismatch, where only baseline data is available in the target domain, and the presence of environmental and operational variability, which introduces additional uncertainty in the target domain, is studied in a very limited capacity.

To address the challenges of domain alignment in the baseline-only target domain under the effect of environmental and operational variability (EOV), this study uses a partial domain separation network. This framework aims to mitigate the influence of EOV in the target domain while simultaneously learning domain-invariant and damage-sensitive features for damage detection, localization, and estimating the severity using a Gaussian regression. The labelled source domain dataset is obtained from the finite element model of the structure. The framework utilizes identified modal parameters obtained from the numerically simulated source domain, where labeled baseline and damaged states are available, and from the experimental target domain, where only baseline measurements are available during training. Since the source domain does not contain the effect of environmental and operational variability, the private source domain has been removed. Both numerical and experimental case studies are conducted to assess the performance of the proposed approach. The organization of this paper is as follows: first, the partial domain separation network is defined, which simultaneously aligns the baseline features from the source and target domains while learning the damage-sensitive features to estimate the damage location and its severity. The effectiveness of the partial domain separation network is then investigated on a numerical illustration of a bridge deck subjected to moving loads under the effect of temperature variations and material and geometric errors. The framework then investigates a laboratory-scale RC frame subjected to a series of ground motions to verify its effectiveness. The results demonstrate that the proposed framework effectively identifies the structural damage in the unknown target domain, even without prior damage information, by leveraging knowledge acquired from the source domain.

\section{Partial domain separation network for damage detection}

This section describes the methodology adopted for domain adaptation between the source and target domains and subsequent damage detection, localization, and severity estimation of the structure. In the domain adaptation, as defined before, the source domain is the domain that contains transferable knowledge, and the label for each sample is known, while the target domain refers to the domain where labeled information is unavailable and to which the knowledge is transferred \cite{farahani2021brief, you2019universal}. In this work, the labelled healthy and damaged dataset from the finite element model of the structure is assumed to be the source domain dataset, and the dataset from the actual structure is the target dataset. It is also assumed that only the baseline dataset (considered "healthy") is available from the target domain. In domain adaptation, both domains share an identical label space, whereas their marginal feature distributions are distinct. The objective is to learn domain-invariant feature representations by aligning the source and target data distributions while preserving the underlying class-specific information. The class-specific information corresponds to the damage-sensitive information such as damage location and severity. As a result, samples from both domains are mapped to a common space, called the aligned domain as shown in Figure \ref{fig:Domain_alignment_Theory}, with similar marginal distributions, enabling knowledge learned from the source domain to generalize effectively to the target domain. The proposed framework aligns the baseline samples from the source and target domains to reduce the domain discrepancy, as shown in Figure \ref{fig:Domain_alignment_Theory}, and a classifier and regression process are trained on the source domain features for localization and severity estimation.

\begin{figure}
\centering
\includegraphics[width=0.85\textwidth]{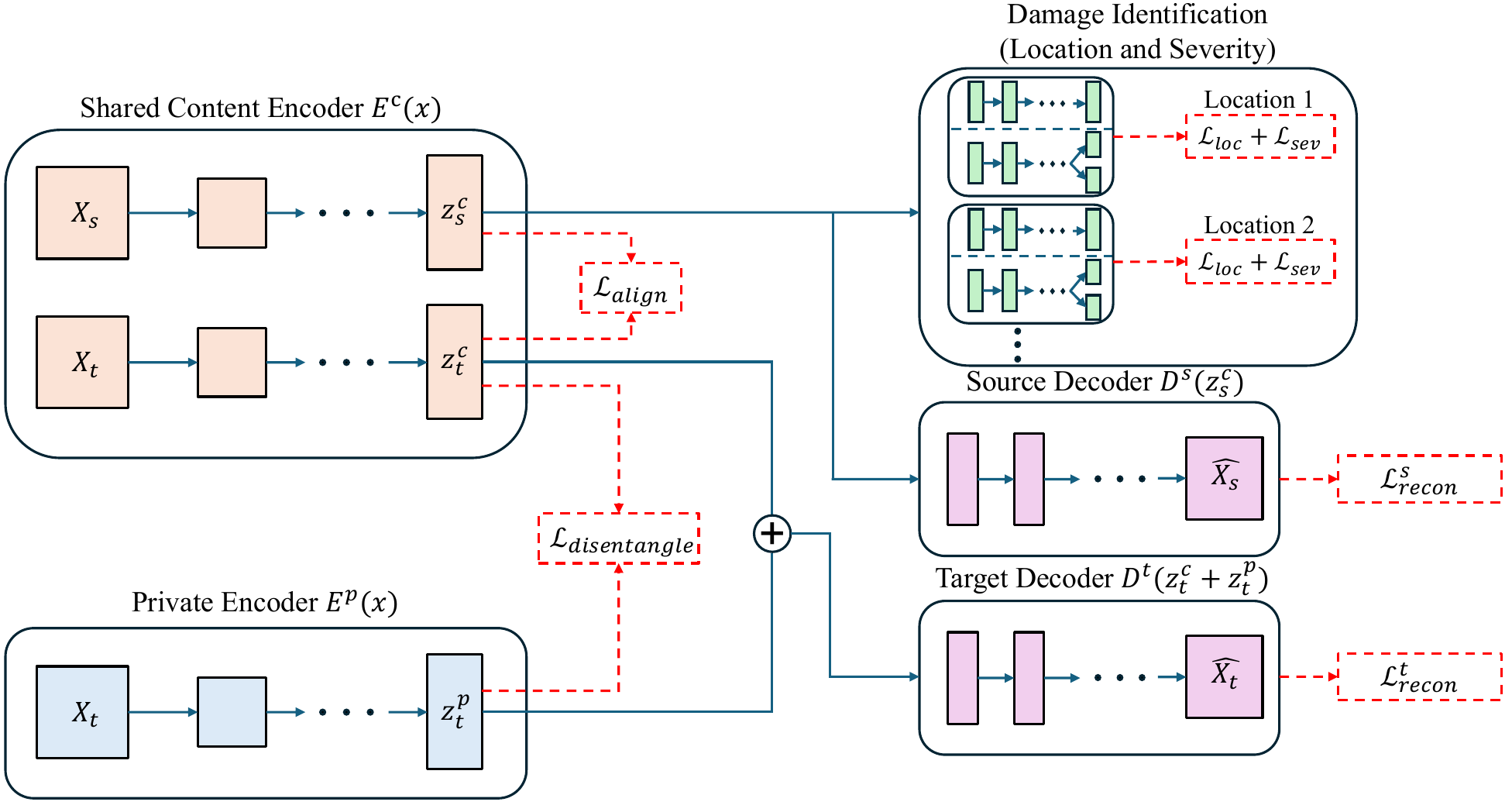}
\caption{Framework for Partial Domain Separation Network}
\label{fig:Framework_PDSN}
\end{figure}

The proposed framework adopts a partial domain separation network that takes labeled numerical data and baseline experimental data under the effect of environmental and operational variability \cite{bousmalis2016domain}. The architecture is explained in Figure \ref{fig:Framework_PDSN}. The framework is based on the idea that the shared content encoder $E^c(x)$ is trained to capture the feature representations that are shared across domains, while the private encoder $E^p(x)$ attempts to capture feature representations specific to that domain. The private encoder is used only on the target domain, which learns the domain-specific representations of the actual structure due to changing environmental or operational conditions. The source domain is assumed to be free from these effects, and the source private encoder is not used. The network is trained to maximize the partition between the shared representations and private representations of the target domain while encouraging the shared representations of the source and target domains to be aligned. Consequently, the shared representation becomes invariant to domain-specific effects, whereas the private representation retains information associated with discrepancies and environmental and operational variability (EOV). By partitioning the latent feature space in this manner, the damage classifier operates exclusively on the shared representation, enabling better generalization from the numerical source domain to the baseline-only experimental target domain. By minimizing the drift between the numerical and experimental domains, the proposed framework preserves damage-sensitive information while simultaneously improving the domain invariance of the shared representations.

Let the dataset in the source domain be denoted as $X_s = \{(x_i^s, y_i^s)\} _{i=1} ^{N_s}$ and in the target domain be denoted as $X_t = \{(x_i^t,y_i^t)\}_{i=1}^{N_t}$, where $x_i^s, x_i^t \in \mathcal{X}$ and $y_i^s, y_i^t \in \mathcal{Y}$, where $\mathcal{X}$ and $\mathcal{Y}$ represents the feature space and label space respectively in the source and target domain. The feature space represents the input vectors of data samples, and the label space represents the possible outputs (damage detection, localization, and severity estimate) for the respective input data sample. Here, $N_s$ and $N_t$ represent the respective sample counts of the source and target domains.
Let the shared content encoder $E^c(x)$ encode the input $x$ into a latent representation $z^c$ that captures features common in both domains, as shown in Figure \ref{fig:Framework_PDSN}. Similarly, the private encoder for the target domain $E^p(x)$ encodes $x_t$ into a latent representation $z^p_t$ that captures domain-specific features. Let $D^s$ and $D^t$ be the decoders for the source and target datasets, which take the hidden representation $z_s^c$ and $[z_t^s;z_t^p]$, respectively, and reconstruct the input features $\hat{x}$. The $[z_t^s;z_t^p]$ represents the concatenation of the feature representations of the target domain from the shared content encoder and the private encoder.

\subsection{Reconstruction Loss}
To ensure that the encoders retain sufficient information to reconstruct the original input and do not collapse to a trivial and uninformative solution while satisfying the domain alignment objective, a reconstruction loss is added, which follows the autoencoder framework \cite{heravi2026zero, bousmalis2016domain, pathirage2018structural}. This loss term encourages the latent space to preserve the structural characteristics of the input, rather than discarding information to satisfy the domain invariance criteria and classification criteria. The reconstruction loss is calculated using the mean squared error (MSE) the input feature vector $x$ and its corresponding reconstructed representation $\hat{x}$: 
\begin{equation}
    \label{MSE_loss_definition}
    \mathcal{L}_{recon} = \frac{1}{N} \sum_{i=1}^{N} \|x_i - \hat{x}_i\|_2^2
\end{equation}
where $N$ is the number of samples in the batch. It also serves as a regularizing function complementary to the classification and domain alignment losses.

\subsection{Alignment Loss}

To reduce the domain shift and align the shared representation from the source and target domains, multi-kernel Maximum Mean Discrepancy (MK-MMD) is minimized as the alignment loss $\mathcal{L}_{align}$ \cite{gretton2012kernel, long2015learning}. 
The MMD is defined as the kernel-based statistical distance measure between two marginal probability distributions in a reproducing kernel Hilbert space (RKHS). $\mathcal{H}_k$ represents the reproducing kernel Hilbert space, and the feature mappings in the RKHS are represented by $\phi(.)$. To minimize the distributional mismatch between the latent features extracted by the shared encoder, $\mathcal{L}_{align}$ is calculated as:
\begin{equation}
    \mathcal{L}_{align} = \left \| \frac{1}{n_s^2} \sum_{i=1}^{n_s} \phi(E^c(x_i^s)) - \frac{1}{n_t^2} \sum_{i=1}^{n_s} \phi(E^c(x_i^t)) \right \|^2_{\mathcal{H}_k}
\end{equation}
where $n_s$ and $n_t$ are the numbers of samples from the respective domains in the batch. The biased estimator using the kernel method is given as \cite{li2015generative}:
\begin{equation}
    \mathcal{L}_{align} = \frac{1}{n_s^2}\sum_{i=1}^{n_s} \sum_{i' = 1}^{n_s}k(E^c(x_i^s),E^c(x_{i'}^s)) - \frac{2}{n_sn_t}\sum_{i=1}^{n_s} \sum_{i' = 1}^{n_t}k(E^c(x_i^s),E^c(x_{i'}^t)) + \frac{1}{n_t^2}\sum_{i=1}^{n_t} \sum_{i' = 1}^{n_t}k(E^c(x_i^t),E^c(x_{i'}^t))
\end{equation}
where $k(p,q)$ represents the kernel function. 

The choice of kernel is critical to ensure low testing error in MMD \cite{gretton2012optimal}. In this work, a combination of multiple RBF kernels is used. Using a broad range of kernel bandwidths is advantageous because the distribution of the shared features changes throughout the learning process. Consequently, different components of the multi-RBF kernel may become more influential at different stages, enabling the MMD loss to effectively detect discrepancies between the distributions. Furthermore, the use of an RBF kernel in MMD is beneficial because the Taylor expansion of the Gaussian function enables the comparison of higher-order statistical moments \cite{li2015generative}. The RBF kernel is given as:
\begin{equation}
    k(p,q) = \sum_{n_k} \exp \left(-\frac{1}{2\sigma_n} \|p-q\|^2 \right)
\end{equation}
where $n_k$ is the number of kernels, and $\sigma_n$ is the bandwidth parameter. Previous studies have demonstrated that satisfactory fault-diagnosis performance can be achieved by combining five kernels with relatively simple bandwidth parameter settings, and therefore bandwidth parameters of 1, 2, 4, 8, and 16 have been selected in this work \cite{li2019multi}. During training, the alignment loss is computed only between the shared representation of the baseline samples from the source and the target domain. By restricting the alignment to the shared baseline, the proposed approach avoids enforcing correspondence between damage-state distributions that exhibit physically meaningful differences across the source and target structures, while enabling the source-trained damage-detection decision boundary to be transferred to the target domain during inference.

\subsection{Disentanglement Loss}
To enable the shared encoder to learn domain-invariant representations while separating domain-specific information, the private encoder is introduced to capture features unique to the target domain. The target domain, or the actual structure, is influenced by various factors such as changing temperature, humidity, boundary conditions, and operational conditions. These effects alter the characteristics of the structure and may lead to false detection of structure; thus, mitigating these effects is necessary for efficient damage detection. The disentanglement loss is trained to remove the effect of these variabilities from the shared representation of the actual structure. The disentanglement loss is defined using an orthogonality constraint between the shared and private latent representations of the target domain.
Let $Z^c_t$ and $Z^p_t$ denote the matrices whose rows correspond to the shared and private latent representations of the target-domain dataset, respectively. Before computing the disentanglement loss, both matrices are normalized by centering them to have zero mean and scaling each representation to have unit $\mathscr{l}_2$ norm, giving $\widetilde{Z}^c_t$ and $\widetilde{Z}^p_t$, respectively. The difference loss is then computed as the squared Frobenius norm of the latent representations:
\begin{equation}
    \mathcal{L}_{disentagle} = \frac{1}{N} ~\|~{(\widetilde{Z}^c_t})^{T}~({\widetilde{Z}^p_t})\|_F^2
\end{equation}
The minimization of $\mathcal{L}_{\mathrm{disentangle}}$ suppresses linear correlations between the shared and private subspaces of the target domain, thereby imposing a soft orthogonality constraint and encouraging the shared representations of the source and target domains to capture common, domain-invariant characteristics.

\subsection{Classification: Localization and Severity}
For the localization and severity estimation of the samples, the labels for the source domain are obtained using the finite element model of the structure. The damage is simulated as the reduction of stiffness in the source domain, and corresponding modal parameters are obtained using the numerical model.
Traditionally, domain adaptation approaches for structural damage detection have primarily focused on the localization of damage, treating it as a classification problem. In this work, the proposed framework addresses two complementary tasks: damage localization and damage severity estimation using a Gaussian regression.
Specifically, damage may occur simultaneously at multiple structural locations, with each location potentially exhibiting a different severity level. Therefore, the shared content representation of the source domain ($z_s^c$), obtained from the shared content encoder, is fed into two downstream task heads, as shown in the damage identification part of Figure \ref{fig:Framework_PDSN}. The first head performs multi-label damage localization across $K$ candidate structural locations, while the second performs location-wise severity estimation using heteroscedastic Gaussian regression, giving the mean and its variance \cite{kendall2017uncertainties, nix1994estimating, lakshminarayanan2017simple}. The severity estimation is gated by the localization output, such that severity is trained and estimated only for locations identified as damaged.

Damage localization is cast as a multi-label classification task, in which any sample can have damage at multiple structural levels simultaneously with different severities. This allows the framework to identify the presence of damage at more than one structural location for any given sample. Unlike multi-class classification, the presence of damage at one location does not prevent the presence of damage at any other location. The shared latent representation from the encoder, $z_s^c$, is passed to a localization (gating) network, $G(.)$, that maps it to $K$ independent logits corresponding to the $K$ possible structural locations for damage. Each logit is then processed through an independent sigmoid activation, $p_k = \sigma(G(z^c))$, to obtain the probability of damage at the corresponding location. The sigmoid activation function is given as $\sigma(a) = \frac{1}{1+e^{-a}}$. These location-wise probabilities serve as the gating for the subsequent severity training and estimation. The localization network is trained using per-location binary cross-entropy, and the loss function is given as:
\begin{equation}
    \mathcal{L}_{loc} = -\frac{1}{K} \sum_{k=1}^{K} w_k  \left [d_k \log(p_k)  + (1-d_k) \log(1-p_k) \right ]
\end{equation}
where $w_k$ is the per location weight and $d_k \in \{0,1\}$ is the damage label for location $k$. The label 0 denotes the baseline condition, and label 1 denotes the presence of damage. 

The severity of the damage is trained using a location-specific heteroscedastic Gaussian expert \cite{he2017mask}. For each location, a dedicated regression network is used to train and predict the severity of damage. This dedicated regression network is termed an expert \cite{Jacobs1991AdaptiveMO}. The regression problem is trained to output two values in the final layer: the predicted mean and variance. This corresponds to a special case of a Gaussian mixture density network where the mixture weight is taken as unity \cite{bishop2006pattern}. The regression problem is trained by minimizing the negative log-likelihood criterion given as:
\begin{equation}
\label{equation_NLL_loss}
    \mathcal{L}_{NLL}(y,\mu(x),\sigma(x)) = \frac{1}{2}\log(\sigma^2_k(x)) + \frac{(y-\mu_k(x))^2} {2\sigma^2_k(x)} + \textrm{const.}
\end{equation}
where, $\mu_k(x)$ is the mean and $\sigma_k^2(x)$ is the variance for any sample input $x$. The negative log-likelihood loss, as shown in equation \ref{equation_NLL_loss}, is susceptible to some problems \cite{valdenegro2022deeper, seitzer2022pitfalls}. 

The gradient of the heteroscedastic Gaussian negative log-likelihood with respect to the predicted mean is $\frac{\partial\mathcal{L}}{\partial\mu} = \frac{\mu(x)-y}{\sigma^2(x)}$. 
Since the predicted variance appears in the denominator, the learning signal for the mean is inversely scaled by the network's own uncertainty estimate. Consequently, if the network predicts a large value of $\sigma_k^2$—whether accurately or due to poor early-stage uncertainty estimates—the gradient used to update the mean is weakened, slowing the correction of prediction errors. Conversely, if $\sigma_k^2$ becomes excessively small during training, the loss assigns very large gradients to the mean prediction, resulting in overconfident updates and unstable optimization. These two failure modes lead to poor numerical conditioning of the training process: large predicted variances can produce vanishing or severely diminished gradients, whereas near-zero variances can result in exploding gradients and an increased risk of overfitting or optimization instability. Therefore, an alternative loss is used, called the $\beta$-NLL loss, which is given as:
\begin{equation}
\label{equation_beta_NLL_loss}
    \mathcal{L}_{\beta-NLL} (y,\mu(x),\sigma(x))= \lfloor \sigma^{2\beta}_k(x) \rfloor  \left( \frac{1}{2}\log(\sigma^2_k(x)) + \frac{(y-\mu_k(x))^2} {2\sigma^2_k(x)} \right)
\end{equation}
where $\lfloor.\rfloor$ is the stop gradient operation, which blocks gradient propagation through the expression enclosed within the parentheses. The constant can be ignored. As a result, the predicted variance acts as a weighting factor for each training sample without being directly optimized through this weighting term, where $\beta$ controls the strength of this weighting. The NLL loss is a special case of $\beta$-NLL loss when $\beta$ is zero. In this work, the severity loss is computed as the weighted average of $\beta$-NLL loss over locations where $d_k = 1$ and is given as:
\begin{equation}
    \mathcal{L}_{sev} = \frac{1}{\sum_{k=1}^{K} \mathcal{I}_k} \sum_{k=1}^{K} \sum_{i \in \mathcal{I}_k} \mathcal{L}_{\beta-NLL} (y_{i,k}, \mu_k(z^c_i),\sigma_k(z^c_i)), \quad \quad \mathcal{I}_k = \{i:d_{i,k} = 1 \}
\end{equation}
where, $\mathcal{I}_k$ represents the set of samples where location $k$ is damaged, and $\mathcal{L}_{\beta-NLL} (y_{i,k}, \mu_k(z^c_i),\sigma_k(z^c_i))$ is the $\beta$-NLL loss for sample $i$ evaluated at expert $k$.
Since a single sample may have damage at multiple locations simultaneously, it can contribute to the severity loss of several experts during training, once per active location — unlike single-label routing schemes, in which each sample is assigned to exactly one expert. At inference, every expert is evaluated on every input, without hard routing: each location $k$ receives its own severity estimate ($\mu_k,\sigma_k$) regardless of whether location $k$ is predicted damaged. The relevance of a given location's severity estimate is determined jointly by consulting its localization probability $p_k$ from the gating network — severity and localization are therefore reported as a coupled but structurally independent pair of outputs per location, rather than through a single hard-routed pipeline.

The total loss is thus a combination of losses for reconstruction, domain alignment, disentanglement, location, and severity, and is given as:
\begin{equation}
    \mathcal{L}_{total} = \mathcal{L}_{recon} + \mathcal{L}_{align} + \lambda_{d} ~\mathcal{L}_{disentangle} + \mathcal{L}_{loc} + \mathcal{L}_{sev}
\end{equation}
where $\lambda_{d}$ is the weight of disentanglement loss.

\subsection{Ensemble Training and Prediction}
A single machine learning model is often limited by its ability to accurately capture the complexity of the underlying parameter space. As a result, it may exhibit poor generalization, sensitivity to random initialization, and inaccurate posterior approximations, leading to predictions that are overconfident, unstable, and poorly calibrated \cite{lakshminarayanan2017simple, entezami2026deep}. These limitations can be mitigated by employing an ensemble of models, in which multiple independently trained machine learning models are combined to aggregate their predictions to improve the reliability of damage detection \cite{lakshminarayanan2017simple, 10.1007/3-540-45014-9_1}. The ensemble-based approach enhances the model's predictive stability and ability to generalize to unseen data, while providing more reliable and better-calibrated uncertainty estimates. In the ensemble strategy for damage detection, the machine learning model is trained $M$ times independently, where each ensemble is initialized with an independent randomization, producing a distinct random weight initialization and a distinct stochastic mini-batch ordering during training. Each member of the ensemble is trained to convergence independently, minimizing the objective end-to-end, with identical architecture and no parameter sharing or information exchange between members during training.  To put it simply, the domain adaptation model is independently trained $M$ times for the same dataset with the same architecture but with different initializations to obtain better generalization capability and uncertainty estimates for damage location and severity.

At the prediction stage, any new input $x_{test}$ is passed through all the $M$ machine learning models of the ensemble members independently. Each member $m$ gives a localization probability of damage $p_{m,k}(x_{test})$ for $k$ locations along with a severity distribution $\mathcal{N}(\mu_{m,k}(x_{test}),\sigma^2_{m,k}(x_{test}))$. The ensemble is treated as a uniformly weighted mixture model, and the sample is predicted using the average of the predicted probabilities from $M$ ensembles as:
\begin{equation}
    \bar{p}_k(x_{test}) = \frac{1}{M} \sum_{m=1}^{M} p_{m,k}(x_{test})
\end{equation}
The predictive entropy for the location prediction is then computed using standard Shannon entropy as:
\begin{equation}
    H[\bar{p}_k (x_{test})] = -~[\bar{p}_k(x_{test})~ \log(\bar{p}_k(x_{test})) ~ - ~ (1-\bar{p}_k(x_{test}))~\log(1-\bar{p}_k(x_{test})) ]
\end{equation}

For the severity estimation of damage using regression, the prediction is a mixture of equally weighted Gaussian distributions. The ensemble mean and total variance of the severity of damage is then computed as:
\begin{equation}
    \mu_k(x_{test}) = \frac{1}{M}\sum_{m=1}^{M}\mu_{m,k}(x_{test})
\end{equation}
\begin{equation}
    \sigma^2_{total,k}(x_{test}) = \frac{1}{M}\sum_{m=1}^{M}\sigma^2_{m,k}(x_{test}) ~+~ \frac{1}{m}\sum_{m=1}^{M}\mu_{m,k}^2(x_{test}) ~-~ \mu_k^2(x_{test})
\end{equation}
In probabilistic deep learning, the predictive uncertainty is decomposed into aleatoric uncertainty and epistemic uncertainty \cite{valdenegro2022deeper, hullermeier2021aleatoric}. Aleatoric uncertainty represents the inherent randomness or irreducible noise present in the observations, such as measurement noise or input uncertainty from the finite element model.  The aleatoric uncertainty may be due to measurement noise from the sensors or data acquisition system, uncertainties in excitation, varying operational conditions, etc. Consequently, even if two samples represent the same baseline or damaged conditions, the difference in their feature representation is due to aleatoric effects. As this uncertainty is inherent to the underlying data-generation mechanism, increasing the amount of training data obtained from the finite element model cannot reduce it. In contrast, epistemic uncertainty arises from uncertainty in the model parameters due to limited knowledge or insufficient training data. It reflects the confidence of the machine learning model in its predictions and can be reduced as more representative training data become available. In the proposed framework, aleatoric uncertainty is learned through heteroscedastic Gaussian regression by predicting an input-dependent variance, whereas epistemic uncertainty is estimated from the variability of predictions across an ensemble of independently trained networks. 
\begin{equation}
\label{variance_breakdown}
    \sigma^2_{aleatoric,k}(x_{test}) = \frac{1}{M}\sum_{m=1}^{M}\sigma^2_{m,k}(x_{test})\quad \textrm{and} \quad 
    \sigma^2_{epistemic,k}(x_{test}) =\frac{1}{m}\sum_{m=1}^{M}\mu_{m,k}^2(x_{test}) ~-~ \mu_k^2(x_{test})
\end{equation}
The mean of the predicted variances over multiple forward-pass samples represents the aleatoric uncertainty, reflecting the inherent noise in the observations, while the variance of the predicted means across the forward-pass samples represents the epistemic uncertainty, arising from uncertainty in the model parameters. 

\subsection{Training and Evaluation Strategy}
In the training phase, the model learns a shared feature extractor that projects both the source- and target-domain datasets into a latent feature space where features are domain-invariant while preserving features that are discriminative for structural damage. Consequently, the learned representation minimizes the shift between the domains while retaining sensitivity to damage-related characteristics required for successful damage detection, localization, and severity estimation. In the multi-label damage localization formulation, each structural location is assigned a binary label: 0 indicates the baseline state, and 1 indicates a damaged location. The network optimization procedure involves two successive operations: forward-pass computation and backward-pass gradient updates. During forward propagation, source-domain and target-domain samples are simultaneously fed into the network to compute the task-specific losses, including the source-domain damage classification loss and the domain alignment loss. These losses, together with the remaining training objectives, are combined to form the overall optimization objective. During backpropagation, gradients of the objective function are propagated through the network, and the Adam optimizer is used for the process \cite{kingma2014adam}. The learning rate scheduler is used using ReduceLROnPlateau to adaptively modify the learning rate during training with a factor of 0.5 \cite{paszke2019pytorch}. 

In the testing phase, the trained ensemble model obtained is used to analyze the previously unseen target-domain data. Each test sample is first processed by the trained network to identify the presence and location of damage, if any, followed by estimation of the corresponding damage severity. The testing data is fed through the shared content encoder to extract the domain-invariant features, which are then subsequently used to predict the damage location and severity. This is repeated for all $M$ ensemble of machine learning models to obtain the predicted mean severity, and aleatoric and epistemic uncertainties, thereby enabling both damage characterization and assessment of the reliability of the predictions. The predictive performance of the proposed framework is assessed on the test dataset using three standard classification measures: precision, recall, and F1-score. Precision measures the fraction of instances classified as positive that are genuinely positive, whereas recall measures the fraction of actual positive instances successfully identified by the model. The F1-score is defined as the harmonic mean of precision and recall. Here, TP, FP, and FN represent the numbers of true-positive, false-positive, and false-negative predictions, respectively:
\begin{equation}
    Precision = \frac{TP}{TP+FP} \textrm{} \quad \quad \quad Recall = \frac{TP}{TP+FN} \textrm{} \quad \quad \quad F1 = \frac{2 ~ Precision~\times~Recall}{Precision~ +~ Recall}
\end{equation}

\section{Numerical Illustration}
A numerical investigation is presented in this section to assess the performance of the proposed framework to identify structural damage in a bridge subjected to varying environmental and operational conditions. The bridge deck is assumed to be a beam which is subjected to moving loads. The source-domain is simulated using a finite element model of a simply supported beam excited by random Gaussian white noise, for which damage labels are available. The target-domain is obtained from the corresponding model subjected to moving traffic loads while incorporating environmental and operational variability to emulate uncertainties in the experimental domain.  The detailed description of the finite element formulation to simulate the response for the target domain is provided in Appendix \ref{appendix_A}.

\begin{figure}
\centering
\includegraphics[width=0.8\textwidth]{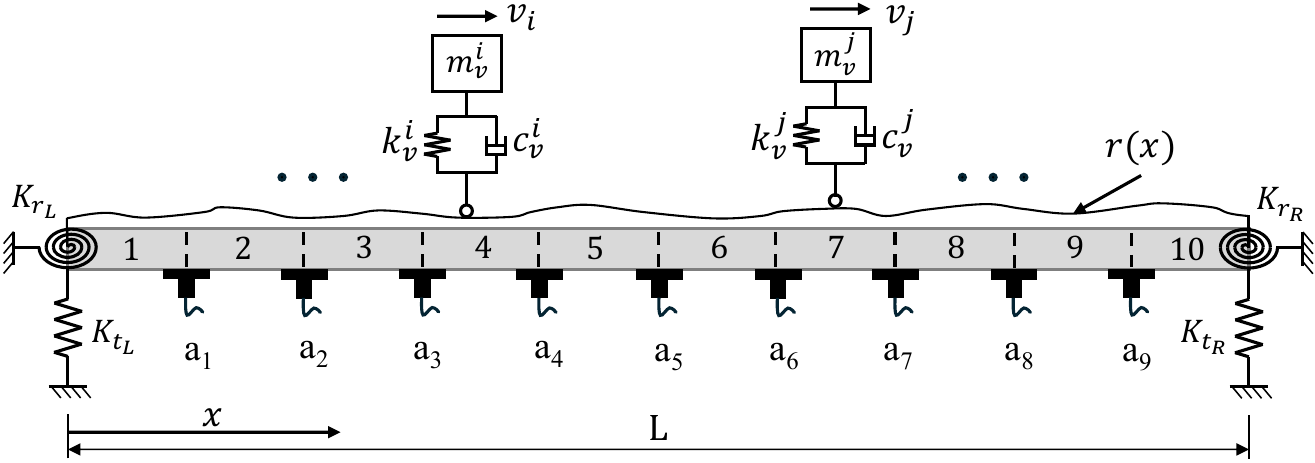}
\caption{Schematic of real structure (target domain): beam with road roughness subjected to moving vehicles}
\label{fig:real_structure_numerical}
\end{figure}

For the target domain beam subjected to moving traffic loads, a spring-damper-mass model is considered to simulate the dynamics of the vehicle, as shown in Figure \ref{fig:real_structure_numerical}. In the figure, $m_v^i$, $k_v^i$, and $c_v^i$ denote the $i$th vehicle mass, stiffness, and damping, and $r(x)$ denotes the road roughness. For the modeling of the vehicle-bridge system, the vehicle is idealized as a single-degree-of-freedom model, while the bridge is discretized into beam finite elements. The beam is modeled using an Euler-Bernoulli beam element of span 30 m by dividing it into 10 elements, accounting for the effects of road roughness. Road roughness ($r(x)$)  represents the longitudinal irregularities of the surface of the bridge and is a significant source of dynamic excitation in vehicle–bridge interaction systems. The road roughness is characterized using the power spectral density function of the road profile as per ISO 8608 \cite{yang2018damping, international2016iso}. The road roughness is computed as:
\begin{equation}
    r(x) = \sum_i \sqrt{2G_d(\eta_i)\Delta\eta} ~(\cos(\eta_ix+\gamma_i))
\end{equation}
where $\eta_i$ is the $i$th spatial frequency, $\Delta\eta$ is the sampling interval of the spatial frequency, and $\gamma_i$ represents the random phase angle. $G_d(\eta_i)$ is the power spectral density function and is given as $G_d(\eta_i) = G_d (\eta_0) (\eta_i/\eta_0)^{-w}$, where $w$ is waviness, and $G_d(\eta_0)$ is obtained based on roughness class from ISO 8608. In this work, the following values of the parameters are assumed to compute road roughness: $\eta_i$ ranges from 0.04 to 100 cycle/m, $\Delta\eta = 0.04$ cycle/m, $w = 2$, $\eta_0 = 0.1$ cycle/m and $G_d(\eta_0) = 16\times10^{-6}$ m\textsuperscript{3}/cycles (class A road).

 The target dataset is obtained by incorporating the following variabilities:

\textbf{Boundary Conditions:} The boundary conditions of an actual bridge differ from those of an ideal simply supported beam. To represent the flexibility of the supports more realistically, the bridge is modeled with both translational and rotational springs at each end, rather than assuming perfectly pinned supports. The mean values of the stiffness of the translational spring $k_t$ and rotational spring $k_r$ are assumed to be $1\times10^{12}$ N-m and  $1\times10^{4}$ N-m/rad.

\begin{figure}
\centering
\includegraphics[width=0.8\textwidth]{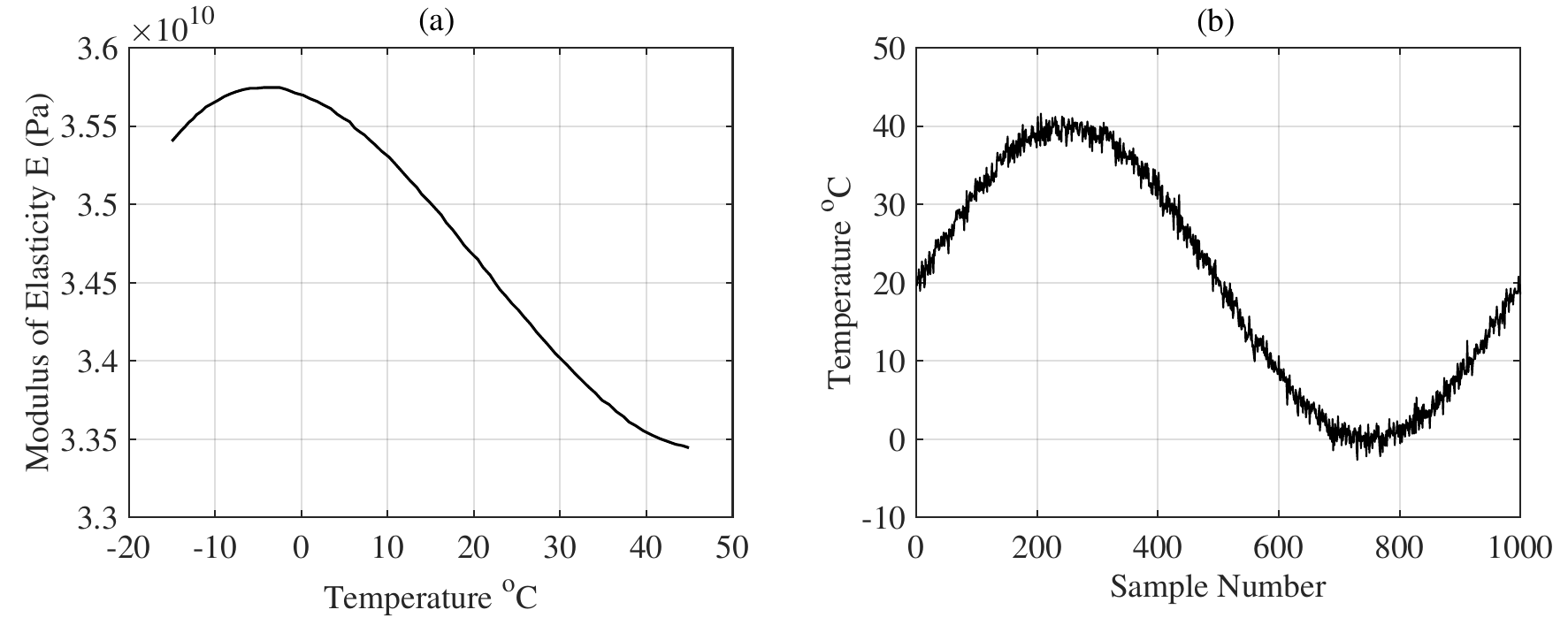}
\caption{(a) Assumed modulus of elasticity of beam with temperature, and (b) temperature variation in training sample }
\label{fig:temp_vs_E}
\end{figure}

\textbf{Temperature Effects:} Temperature variations affect the mechanical properties of the material, resulting in changes in the stiffness and dynamic response of the structure. Consequently, the changes in structural response induced by damage may be masked by variations in temperature. The modulus of elasticity of the beam is assumed to vary with temperature as shown in Figure \ref{fig:temp_vs_E} (a) \cite{yan2005structural}. The translational and rotational springs used to model the boundary conditions are also assumed to vary with respect to temperature and are computed as $E(T) = E_0(1-\alpha \Delta T)$, where $\Delta T $ is the difference between the temperature of the beam and a reference temperature, and $E_0$ is the mean stiffness. The reference temperature is taken as 20\textsuperscript{o}C, and $\alpha$, the coefficient of thermal expansion, is assumed to be $1\times10^{-6}$/\textsuperscript{o}C. The temperature for the training data is assumed to follow a sine curve for seasonal variation plus a random component for day-to-day fluctuations, as shown in Figure \ref{fig:temp_vs_E} (b).

\textbf{Geometry and Material Effects:} Accurate measurement of the material and geometric parameters of an actual structure is often challenging. In the target domain, the depth of the beam is modeled as spatially random variables with assumed mean values. The covariance matrix is defined using an exponential autocorrelation function \cite{zhang1996sfem}:
\begin{equation}
    \Sigma(x_i,x_j)=\sigma^2e^{-\frac{|x_i-x_j|}{L_c}}
\end{equation}
where $L_c$ denotes the correlation length, assumed to be 25\% of the length of the beam, and $\sigma$ represents the standard deviation of the property. The mean value of breadth and mass density are assumed to be 0.2 m and 2400 kg/m\textsuperscript{3}, respectively. The mean value of the depth is assumed to be 2.25 m with a coefficient of variation of 2\%. The realizations of the material properties for training and testing samples are generated by assuming a multivariate normal distribution using MATLAB. The damping in the system is assumed to be Rayleigh damping with a 2\% damping ratio in the first five modes.

\textbf{Vehicle Properties:} For the spring-mass vehicle model, the average mass and stiffness of the vehicle are assumed to be 1500 kg and 170 kN/m. The damping ratio of the vehicle model is taken to be 20\%. The vehicle arrival times are generated according to a Poisson process with an occurrence rate of 2 \cite{chen2009bridge}. The mean velocity of traffic is taken to be 20 m/s, considering 25 vehicles. In the target domain, vehicle mass and speed are modelled as uniformly distributed random variables. Their respective samples are obtained through Latin hypercube sampling (LHS), considering variations of $\pm 20\%$ in mass and $\pm 2.5\%$ in velocity.

\textbf{Measurement Noise:} In real scenarios, acceleration measurements from the structure are often affected by measurement noise.  The acceleration
is measured at nine equidistant locations as shown in Figure \ref{fig:real_structure_numerical}. To account for measurement noise in the moving load test, 5\% zero-mean Gaussian white noise is added to each acceleration response. 

\begin{figure}
\centering
\includegraphics[width=0.7\textwidth]{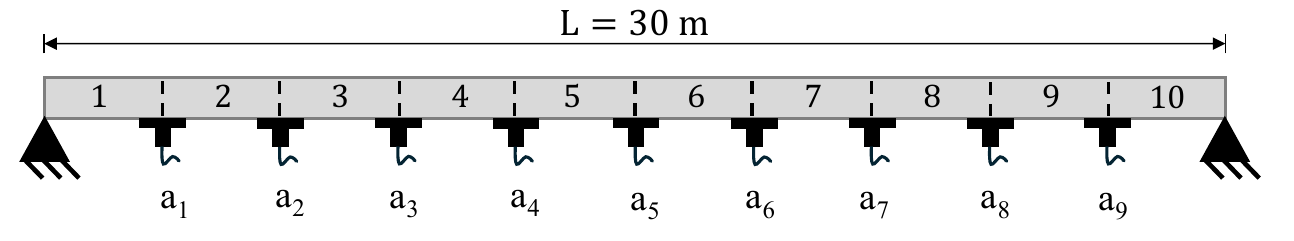}
\caption{Schematic of finite element model of simply supported beam (source domain) subjected to random white noise}
\label{fig:numerical_beam_source}
\end{figure}

The simulation of the source-domain dataset requires the excitation forces to be applied to the finite element model. If these excitation measurements were available, the same inputs could be applied to the source-domain finite element model to generate samples under identical loading conditions, thereby reducing the source–target mismatch. However, in practice, the exact form of the excitation and its corresponding measurements in the target domain are difficult to measure and often assumed to be unavailable. In this scenario, the source-domain dataset is generated by subjecting the beam to a random Gaussian white-noise excitation. The beam is modeled as an Euler–Bernoulli beam with a length of 30 m and is discretized into 10 finite elements, as illustrated in Figure \ref{fig:numerical_beam_source}. In the source domain, the beam is assumed to be simply supported, with hinged supports at both ends. The material properties of the beam are defined at a reference temperature of 20\textsuperscript{o}C. Since accurately measuring the geometric properties of an actual bridge is challenging, the source-domain beam is assumed to have a constant flexural rigidity (EI) throughout its length. The modulus of elasticity is taken at the reference temperature and is kept identical for all source-domain realizations. The breadth and depth of the beam are assigned the mean values used in the target domain. Furthermore, to account for geometric measurement errors, the beam depth is reduced by 10\%. As the source-domain beam is excited only by white noise and does not include moving traffic loads, the effect of road surface roughness is not considered. The damping in the system is assumed to be Rayleigh damping with a 2\% damping ratio in the first five modes. The acceleration responses are measured at the same locations as those considered in the target domain. To account for measurement uncertainty and introduce variability into the source-domain data, zero-mean Gaussian white noise with a noise level of 5\% is added to the acceleration responses.

To simulate the damaged condition of the beam in the source domain and generate the labeled damaged dataset, the flexural rigidity is reduced by decreasing the depth of the beam cross-section. The damage is assumed to affect only the flexural rigidity, while the mass of the beam remains unchanged. The data label for each baseline element is assigned a value of 0, whereas the label for a damaged element is assigned a value of 1. The damage severity is simulated by progressively reducing the depth of the beam cross-section from 4\% to 40\% in increments of 4\%. For the baseline condition, the dynamic response of the beam is simulated for 1000 realizations. For the damaged condition, 1000 damage realizations for each location or element of damage are generated. For the target domain, 1000 realizations of the baseline dataset are obtained.

The dynamic response, in this case acceleration, is computed using the Newmark-$\beta$ algorithm with $\gamma = 0.5$ and $\beta = 0.25$ for unconditional stability at a sampling frequency of 2000 Hz. Dynamic responses are obtained from both the source and target domains, followed by the extraction of modal properties, namely natural frequencies and mode shapes, using the Enhanced Frequency Domain Decomposition (EFDD) method \cite{brincker2001modal, brincker2001damping}. The first four modal parameters are identified from both the source and target domains. The identified modal parameters from both domains are processed identically, and the mode shapes are scaled to a unit norm for all the realizations. The input data in the machine learning model for the source and target domains are the modal parameters identified from the measured acceleration response from the numerical or finite element model and the actual structure. To illustrate the discrepancy in modal parameters between the numerical model in the source domain and the corresponding target-domain structure, the relative errors in the natural frequencies of the two domains are presented in Table \ref{freq_comparison_numerical_1}. A significant discrepancy is observed between the source and target domains. The table also reports the standard deviation of the natural frequencies in the target domain, which increases with the mode number, highlighting the variability introduced by uncertainties associated with boundary conditions, temperature variations, geometric and material properties, and moving vehicle loads.

The testing dataset is used to evaluate the generalization capability of the proposed framework on data that are not used during model training. It provides an unbiased assessment of the model's ability to identify the structural condition under previously unseen variations and operating conditions. The target-domain test dataset is generated by incorporating the considered sources of uncertainty, including boundary conditions, temperature effects, geometric and material properties, vehicle properties, and measurement noise. The dataset comprises of modal parameters corresponding to both baseline and damaged structural conditions, with different damage severity levels considered for the damaged cases. The damage is generated by reducing the depth of the beam based on the severity. These responses are generated under randomly sampled temperature conditions to account for the variability associated with environmental effects. For testing, 100 realizations of baseline modal parameters and 200 realizations of damaged modal parameters, 20 realizations for each location, are obtained.

\begin{table}[]
\caption{Comparison of frequency between source and target domains}
\label{freq_comparison_numerical_1}
\centering
\begin{tabular}{l cc cc cc cc}
\toprule
\multirow{2}{*}{Domain} & \multicolumn{2}{c}{First Mode} & \multicolumn{2}{c}{Second Mode} & \multicolumn{2}{c}{Third Mode} & \multicolumn{2}{c}{Fourth Mode} \\
\cmidrule(lr){2-3} \cmidrule(lr){4-5} \cmidrule(lr){6-7} \cmidrule(lr){8-9}
 & Freq. (Hz) & $\sigma$ &  Freq. (Hz) & $\sigma$ &  Freq. (Hz) & $\sigma$ &  Freq. (Hz) & $\sigma$ \\
\midrule
Source          & 3.893 &  - & 15.517 & -  & 34.926 & -  & 62.177 & -  \\
Target          & 4.2 & 0.075 & 17.1942 & 0.292 & 38.722 & 0.677 & 68.786 & 1.470 \\
Relative Error  & 7.883\% & -  & 10.809\% &  - & 10.868\% & -  & 10.629\% & -  \\

\bottomrule
\end{tabular}
\end{table}

\begin{table}[htbp]
\centering
\caption{Network architecture of the framework}
\label{tab:architecture}
\resizebox{\textwidth}{!}{%
\begin{tabular}{@{}l l l l l l@{}}
\toprule
\textbf{Component} & \textbf{Layer} & \textbf{Type} & \textbf{In $\rightarrow$ Out} & \textbf{Activation} & \textbf{Dropout / BatchNorm} \\
\midrule

\multirow{5}{*}{\textbf{1. Shared Content Encoder} (40$\to$32)}
 & fc1    & Linear & 40 $\to$ 128  & ReLU & Dropout(0.2) \\
 & fc2    & Linear & 128 $\to$ 256 & ReLU & Dropout(0.2) \\
 & fc3    & Linear & 256 $\to$ 128 & ReLU & Dropout(0.2) \\
 & fc4 & Linear & 128 $\to$ 32 & -- & -- \\
\midrule

\multirow{5}{*}{\textbf{2. Private Encoder} (40$\to$32)}
 & fc1    & Linear & 40 $\to$ 128  & ReLU & BatchNorm1d(128) $\to$ Dropout(0.2) \\
 & fc2    & Linear & 128 $\to$ 256 & ReLU & BatchNorm1d(256) $\to$ Dropout(0.2) \\
 & fc3    & Linear & 256 $\to$ 128 & ReLU & BatchNorm1d(128) $\to$ Dropout(0.2) \\
 & fc4 & Linear & 128 $\to$ 32 & -- & -- \\
\midrule

\multirow{3}{*}{\textbf{3. Decoder (source)} (32$\to$40)}
 & fc1    & Linear & 32 $\to$ 128 & ReLU & BatchNorm1d(128) \\
 & fc2    & Linear & 128 $\to$ 64 & ReLU & BatchNorm1d(64) \\
 & fc3 & Linear & 64 $\to$ 40  & -- & -- \\
\midrule

\multirow{3}{*}{\textbf{4. Decoder (target)} (64$\to$40)}
 & fc1    & Linear & 64 $\to$ 128 & ReLU & BatchNorm1d(128) \\
 & fc2    & Linear & 128 $\to$ 64 & ReLU & BatchNorm1d(64) \\
 & fc3 & Linear & 64 $\to$ 40  & -- & -- \\
\midrule

\multirow{2}{*}{\textbf{5. Localization Network} (32$\to$10)}
 & fc1    & Linear & 32 $\to$ 16 & ReLU & Dropout(0.2) \\
 & fc2 & Linear & 16 $\to$ 10 & -- & -- \\
\midrule

\multirow{4}{*}{\parbox{4cm}{\textbf{6. Severity Network} (for each location)}}
 & fc1     & Linear & 32 $\to$ 64 & ReLU & Dropout(0.3) \\
 & fc2     & Linear & 64 $\to$ 16 & ReLU & Dropout(0.3) \\
 & fc3  & Linear & 16 $\to$ 2  & -- & -- \\
 & \multicolumn{4}{l}{\parbox{10cm}{}} & \\

\bottomrule
\end{tabular}%
}
\end{table}

\subsection{Domain Adaptation Architecture}
The domain adaptation architecture consists of fully connected layers in the shared content encoder, private encoder, source decoder, target decoder, localization network, and severity network. A fully connected (FC) layer comprises of a set of neurons in which each neuron receives input from every neuron in the preceding layer, enabling all features from the previous layer to contribute to the computation of each output neuron. The fully connected layer involves a linear transformation of the data using weight and bias parameters followed by a non-linear activation function. ReLU function has been used as an activation function, which gives the same as the input if it is positive and returns zero if the input is negative, and is defined as $ y=max(0,x)$.

Additionally, dropout and batch normalization techniques have also been employed. Dropout is a regularization method that randomly deactivates a subset of neurons in a layer during training, thereby reducing co-adaptation among neurons and improving the generalization capability of deep neural networks \cite{srivastava2014dropout}. Batch normalization is used in the private encoder part of the network. Batch normalization is used to normalize the activations of each layer using mini-batch statistics and subsequently applies learnable scaling and shifting parameters, leading to faster convergence, improved optimization stability, and reduced sensitivity to parameter initialization \cite{ioffe2015batch}. The detailed architecture of the network used is shown in Table \ref{tab:architecture}. During training, the proposed framework optimizes three objectives simultaneously: domain alignment, damage localization, and damage severity estimation, each of which requires a different subset of the available data. For the domain alignment task, only baseline samples from the source domain are used together with baseline samples from the target domain, whereas the damage localization and severity estimation tasks are trained using the complete labeled source-domain dataset, which includes both baseline and damaged samples. To ensure efficient utilization of all available training data in each epoch, the damaged source-domain data are first divided into mini-batches. For every damaged mini-batch, baseline samples are randomly drawn from both the source and target domains. The sampled baseline source and target data are used to compute the domain alignment loss, while the sampled baseline source data combined with the damaged mini-batch are used to train the damage localization and damage severity estimation heads. This sampling strategy enables all three training objectives to be optimized jointly within each training epoch while maintaining the baseline-only alignment assumption between the source and target domains. The network is trained using the PyTorch deep learning framework and is trained for 100 epochs for each member of the ensemble. The learning rate used is 0.001 with weight decay of 0.0001. The exponential decay rates for the first and second moment estimates ($\beta_1, \beta_2$) used are 0.9 and 0.999, respectively.  The training dataset is partitioned randomly into training and validation subsets in 80:20 split. A batch size of 64 is used during training, and a total of 5 members in the ensemble are trained independently. The weight for the disentanglement loss is set to 0.5. Prior to training, the input features were standardized using the mean and standard deviation computed from the undamaged data in the source-domain training dataset. The same scaling parameters were subsequently applied to the target-domain data to ensure consistent preprocessing across domains and avoid information leakage. During the testing phase, the same scaling parameters are applied to the test dataset to ensure similar effects.

\subsection{Damage Detection Results}

\begin{figure}
\centering
\includegraphics[width=1\textwidth]{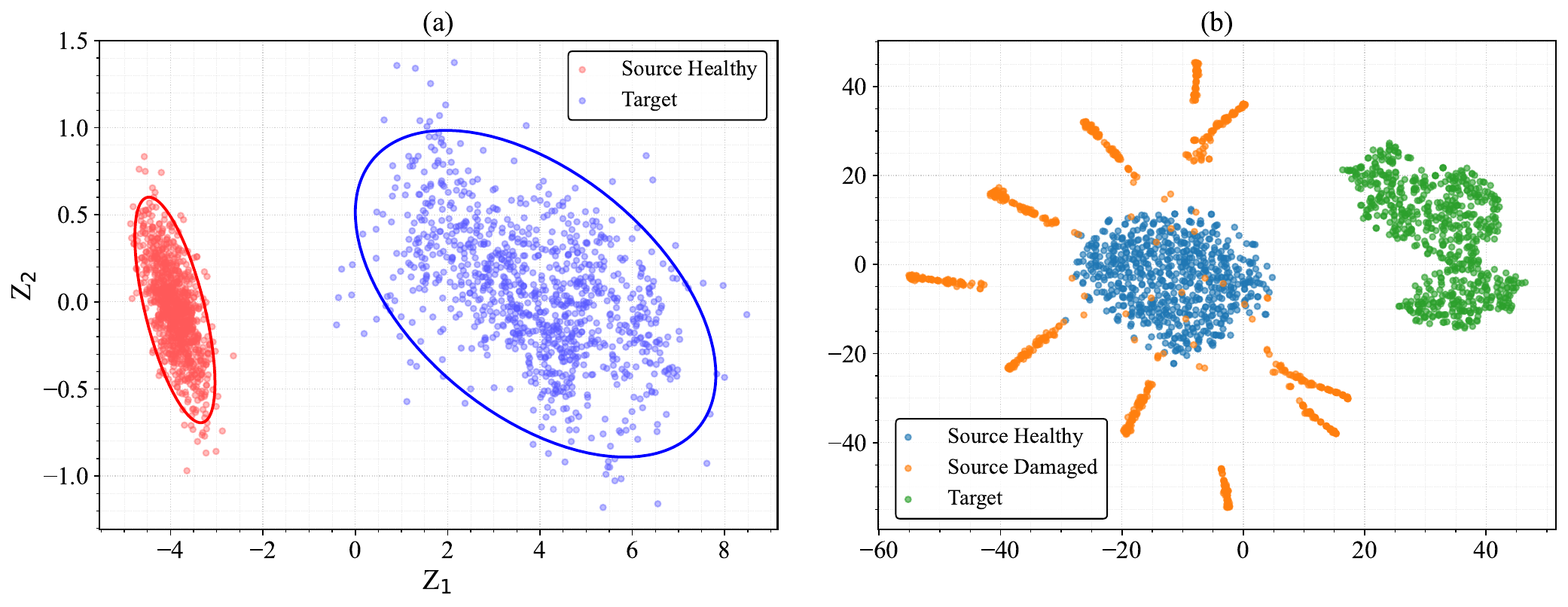}
\caption{(a) Spread of baseline data from source and target domains along the principal axis, and (b) t-SNE distribution of training data from source and target domains}
\label{fig:pca_spread_numerical}
\end{figure}

To illustrate the influence of environmental and operational variability (EOV) on the target-domain dataset, a scatter plot of the baseline samples from the source and target domains projected onto the first two principal components is presented in Figure \ref{fig:pca_spread_numerical} (a). The ellipse around the spread indicates that 95\% of the data is inside the curve. The target-domain samples exhibit a substantially larger spread than the source-domain samples, reflecting the variability introduced by environmental and operational effects. This increased variability highlights the importance of the private encoder, which is designed to capture EOV-specific information, thereby allowing the shared content encoder to learn domain-invariant, damage-sensitive representations that are common to both domains. 

\begin{figure}
\centering
\includegraphics[width=0.8\textwidth]{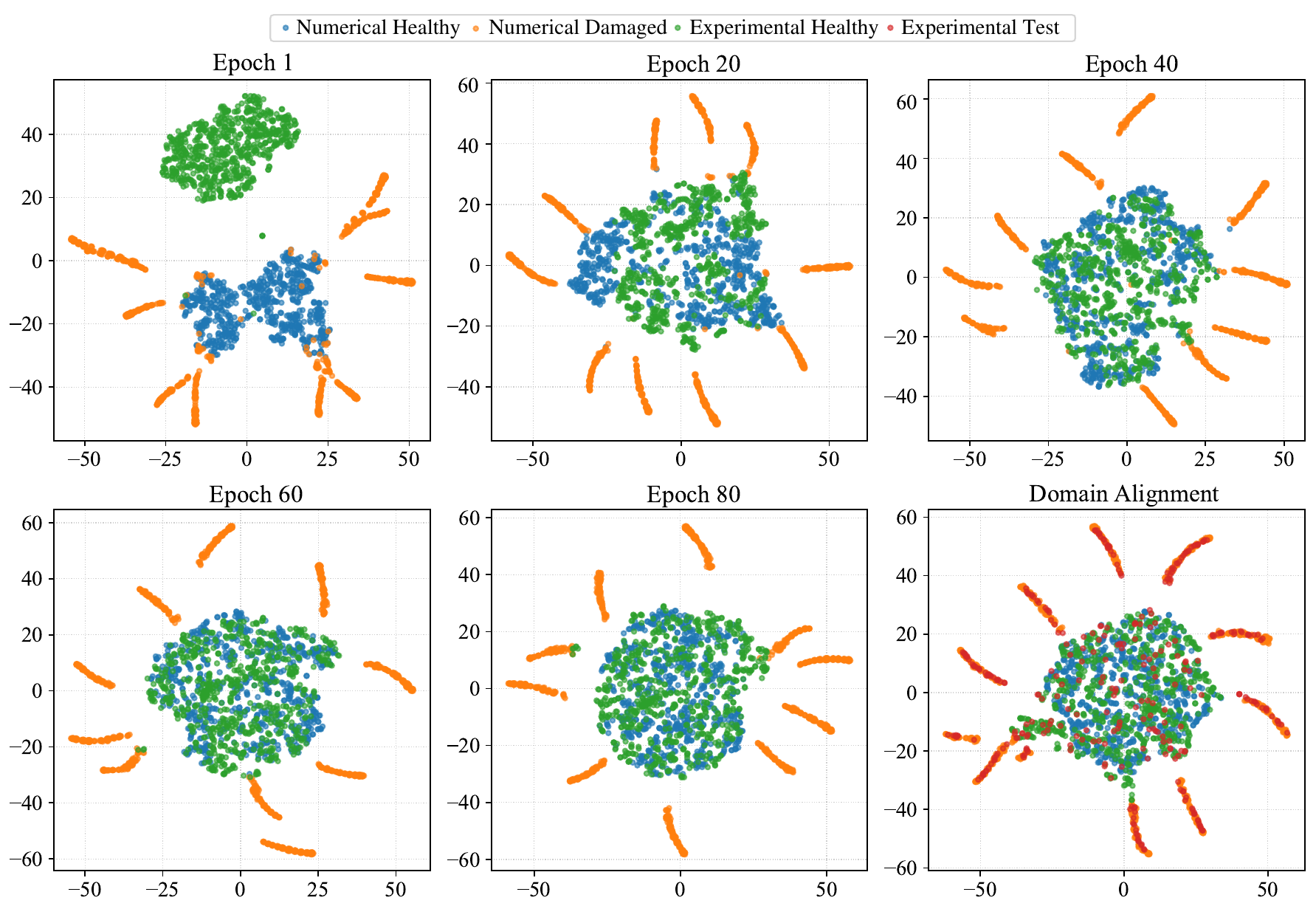}
\caption{The t-SNE visualization of the source and target domains at different stages of training }
\label{fig:domain_alignment_tsne}
\end{figure}

The domain alignment process during training is visualized using t-distributed Stochastic Neighbor Embedding (t-SNE), a non-linear dimensionality reduction technique that projects high-dimensional feature representations into a two-dimensional space for visualization. Before training, a clear gap between the source and target domain datasets can be observed indicating a mismatch between the datasets, as shown in Figure \ref{fig:pca_spread_numerical} (b). Figure \ref{fig:domain_alignment_tsne} presents the evolution of the feature distributions at different stages of training. As training progresses, the source and target domains gradually move closer in the feature space, with the baseline samples from both domains becoming increasingly aligned. In the final t-SNE plot, the target-domain test samples are also included along with the training data. These test samples show a complete overlap with the aligned training distributions, indicating that the learned representation is able to generalize the domain alignment to the previously unseen target-domain data. Similar alignment is observed in all the members trained in the ensemble.

\begin{figure}
\centering
\includegraphics[width=1\textwidth]{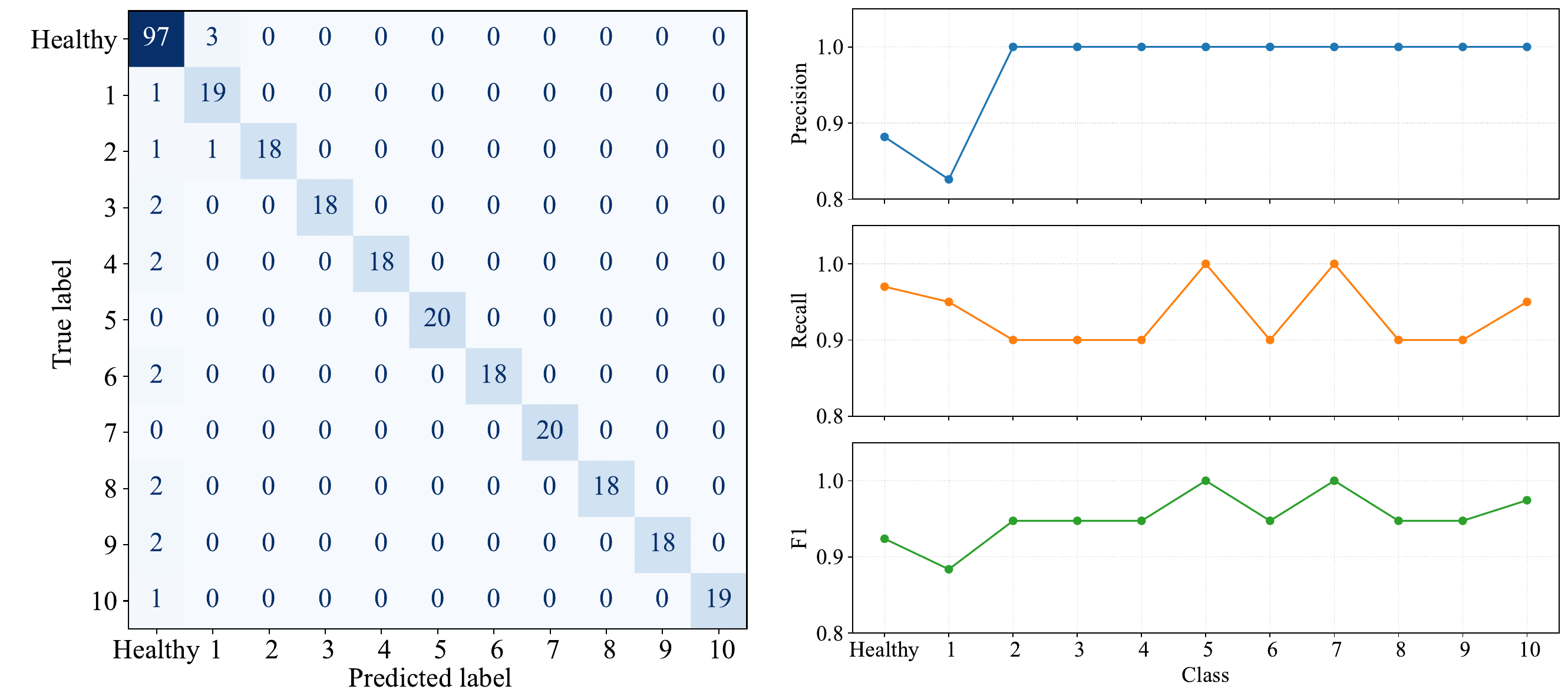}
\caption{Confusion matrix and evaluation metrics for classification results for the numerical illustration}
\label{fig:confusion_numerical}
\end{figure}

The testing data is then used to predict the location of damage along with its severity using the ensemble of members. The localization results, computed using the average of the predicted probabilities from M ensembles, are shown using a confusion matrix, and the evaluation metrics corresponding to the class labels are shown in Figure \ref{fig:confusion_numerical}. The ith class label corresponds to the ith location in the beam. If the predicted probability for a test sample is greater than 0.5, the corresponding location is classified as damaged; otherwise, it is classified as undamaged. The overall accuracy of the damage location is obtained as 94.33\%, with only 17 samples misclassified out of the total 300 test samples. The model achieves perfect precision for all damage classes from 2 to 10, showing that the predicted damage cases are highly reliable, with no false alarms. The baseline and label 1 (location 1) categories show slightly lower precision values of 0.88 and 0.83, respectively, mainly because a small number of damaged samples are classified as baseline or class 1. The lower recall observed for six of the ten damage classes follows a similar pattern, where a small portion of the damaged samples are incorrectly identified as baseline. Despite this, the F1-scores remain high across all classes, ranging from 0.88 to 1.00, with the lowest value obtained for class 1 due to its lower precision. Overall, the results show that the model is generally conservative in predicting damage: it produces very few false damage alarms, although it occasionally fails to detect damage at some locations. The mean predictive entropy of the ensemble's localization probability for each damage location is computed as the Shannon entropy. The entropy shows that 95\% of the test samples show entropy less than 0.0654 nat, while the maximum entropy computed is 0.6931 nat (corresponding to $\bar{p}_k = 0.5$), showing complete uncertainty in limited samples. The small value of the entropy indicates that the model produces confident and reliable predictions consistently across all locations, which is also seen from the evaluation metrics.

\begin{figure}
\centering
\includegraphics[width=1\textwidth]{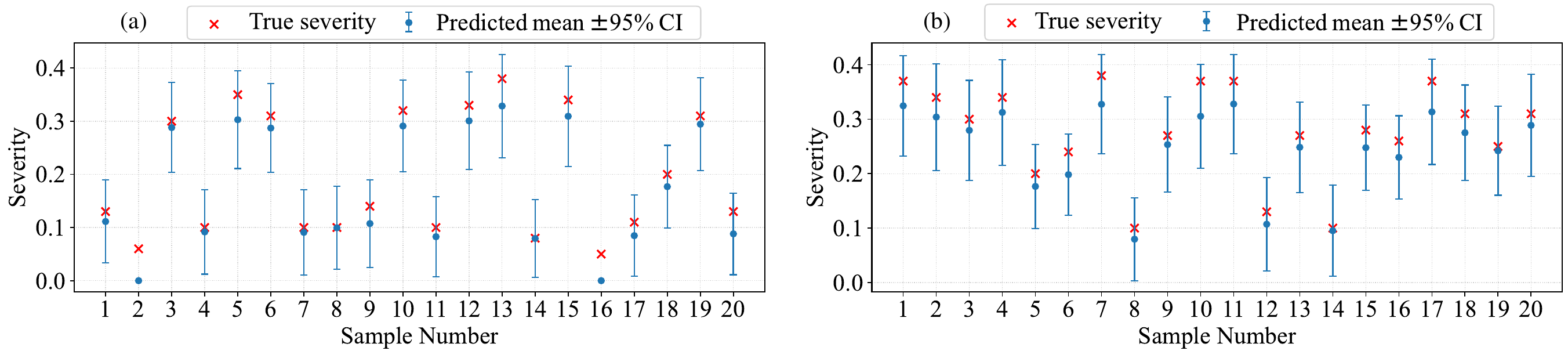}
\caption{ Comparison of predicted severity and its confidence interval with the true severity for (a) damage at location 2, and (b) damage at location 5}
\label{fig:severity_regression_num}
\end{figure}

\begin{figure}
\centering
\includegraphics[width=1\textwidth]{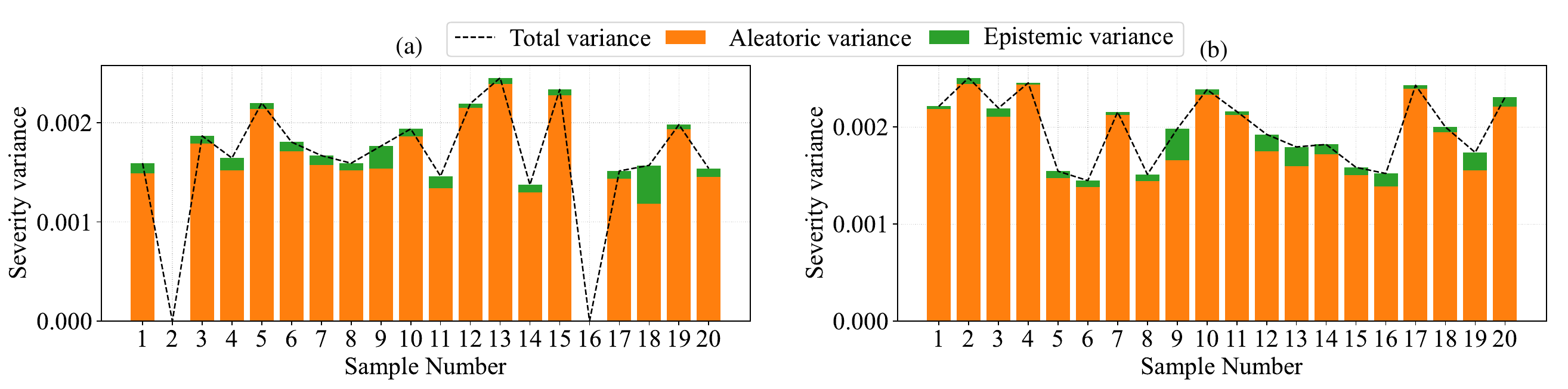}
\caption{ Breakdown of predicted severity into its aleatoric and epistemic components for (a) damage at location 2, and (b) damage at location 5}
\label{fig:severity_breakdown}
\end{figure}

For the mean and variance of the severity for corresponding damage locations using the ensemble, a mixture of weighted Gaussian distributions is used with equal weights. The total variance from the ensemble is then broken down into its aleatoric component and epistemic component as described in equation \ref{variance_breakdown}. If any damaged sample in the test is wrongly identified as baseline, the predicted mean severity and its variance are zero. Figure \ref{fig:severity_regression_num} (a) and (b) present the mean value of predicted severity, its confidence interval, and the true value of the severity for the 20 test samples for damage at locations 2 and 5, respectively. The predicted mean value of severity closely tracks the true severity across most samples, with the true value falling within the 95\% CI in all cases. A mild systematic under-prediction is observed at higher severity levels (e.g., samples 5, 13, and 15 at Location 2; samples 1, 7, 10, 11, and 17 at Location 5), where the predicted mean falls consistently below the true value by approximately 0.02–0.05, suggesting the model is conservative in estimating severe damage. Notably, at Location 2, samples 2 and 16 show predicted severities collapsing to zero despite non-zero true severity (0.06 and 0.05, respectively). These correspond to instances where the localization head assigned low damage probability to this location, and the sample is incorrectly identified. This estimate of severity is a reflection of the localization confidence rather than genuine certainty about the true severity.  Similar results for severity are obtained at other locations using the ensemble. For all the damaged test instances, the pooled MAE for the severity across the ensemble is obtained as 0.0278, with the maximum MAE at location 6.

The total predictive variance is decomposed into its aleatoric and epistemic components for all test samples at the same damage location, as illustrated in Figure \ref{fig:severity_breakdown}. For both damage locations, the aleatoric component accounts for the majority of the predictive uncertainty, contributing approximately 86–95\% of the total variance across nearly all test samples. In comparison, the epistemic component contributes only 5–14\% of the total variance. This trend indicates that the ensemble members produce highly consistent severity estimates, resulting in only a small degree of model disagreement. As a result, the uncertainty associated with the predictions arises mainly from the inherent variability in the data and measurement process, rather than from a lack of confidence or disagreement among the models themselves. The classification and regression results demonstrate that the proposed framework is able to effectively transfer knowledge from the labeled source domain to the target domain, even though only baseline target samples are available during training. The learned domain-invariant features generalize well to previously unseen target-domain data, enabling accurate damage localization and damage severity estimation without requiring labeled damaged samples from the target domain.

\section{Experimental Illustration}

In this section, a laboratory-scale experimental study is presented to demonstrate the effectiveness of the proposed framework. A series of shake table experiments is conducted on a four-story reinforced concrete (RC) frame to evaluate the performance of the proposed damage detection methodology under experimental conditions \cite{kumar2020detection, kundu2025truncated}. 
\begin{figure}
\centering
\includegraphics[width=0.75\textwidth]{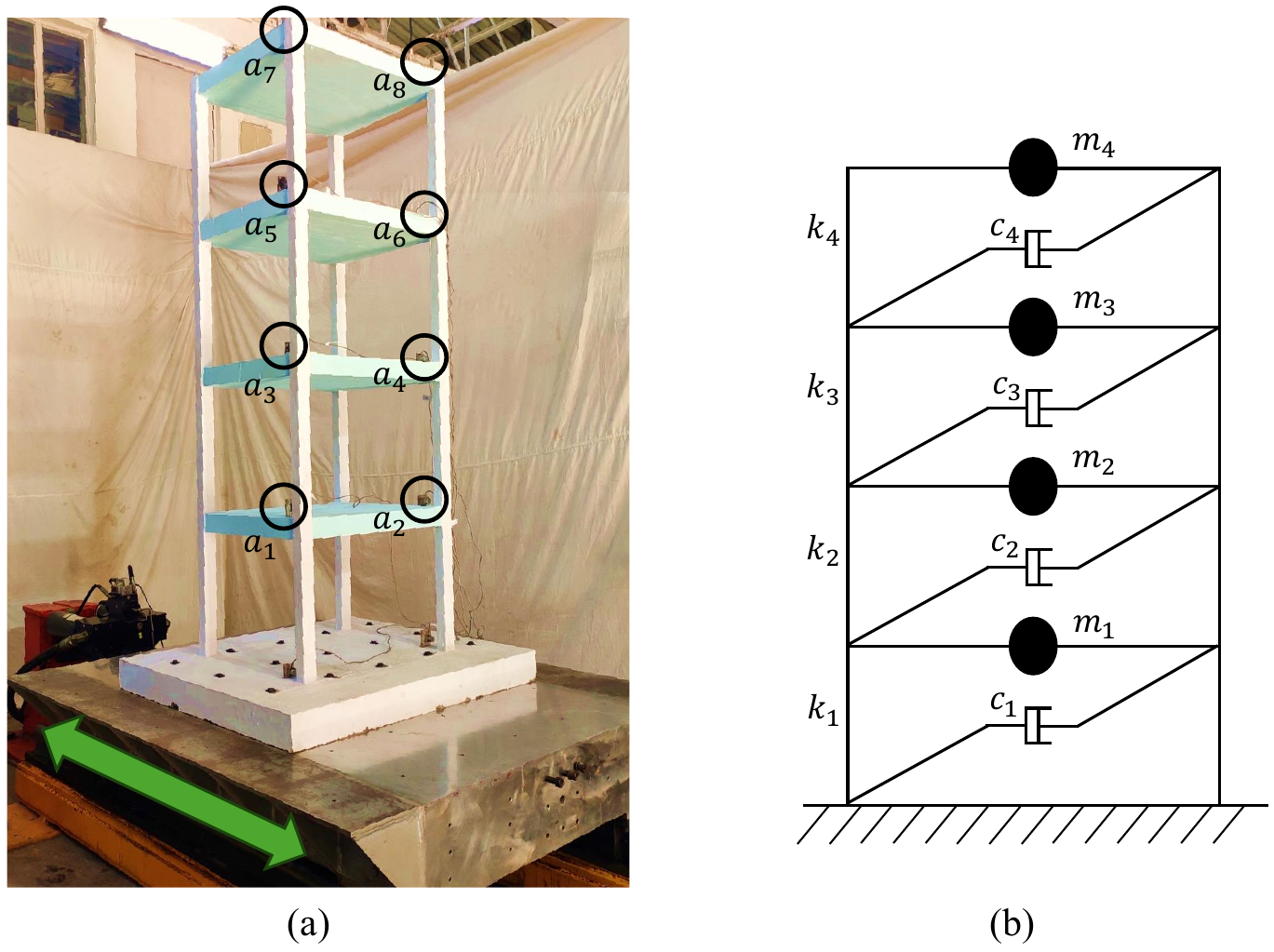}
\caption{(a) Experimental setup of RC frame on shake table (target domain), and (b) schematic of simulated structure using finite element formulation (source domain)}
\label{fig:experimental_setup}
\end{figure}
The experimental RC frame is subjected to a series of ground motion excitations and represents the target domain in the proposed framework. The experimental responses inherently capture real-world uncertainties, thereby providing a realistic target domain for evaluating the proposed methodology. The span of each story is 535 mm along the direction of ground motion, and 750 mm across the direction of applied ground motion. The height of each story is 440 mm, and the thickness of the slab is 60 mm for each floor. The cross sections of each beam and column are 35 mm $\times$ 60 mm and 50 mm $\times$ 35 mm, respectively. For the construction of the RC frame, micro-concrete and sand are mixed to prepare the mortar, and the mean 7-day compressive strength of the mortar mix was obtained as 24.40 N/mm\textsuperscript{2}. The reinforcement bars provided are of 3 mm, 4 mm, and 6 mm diameter, and the grade of steel is Fe500. The mass of the stories is 69 kg, 69 kg, 69 kg, and 65 kg for the first, second, third, and fourth stories, respectively.

The ground motions are provided using the servo-hydraulic shaking table facility at the Structural Engineering Laboratory of Indian Institute of Technology Kanpur, India. The direction of shaking is shown using a green arrow in Figure \ref{fig:experimental_setup} (a). A sequence of ground motion excitations with progressively increasing intensities is applied to the RC frame, with the peak ground acceleration (PGA) starting from 0.05 g. The ground motions are generated by scaling the amplitude of a time-scaled acceleration record measured at Chihaya Station during the 1995 Kobe earthquake. In addition, before the application of ground motions and between successive tests with the scaled ground motion excitations, the RC frame is subjected to a low-amplitude white Gaussian noise (WGN) base excitation with a peak ground acceleration (PGA) of 0.05 g. The resulting vibration responses from the white noise excitation are used to estimate the modal parameters of the progressively damaged structure using linear system identification. To measure the acceleration, each story is instrumented with two accelerometers, with two additional accelerometers to measure the response at the base of the frame. In this work, the accelerometers placed at the base of the frame are not used. The accelerometers used are strain gauge-based accelerometers from Honeywell (https://www.honeywell.com/), and the data are recorded using a 24-bit Data Acquisition System from National Instruments (https://www.ni.com/en-in.html) at a sampling frequency of 2000 Hz. The acceleration response at each story is obtained as the average of the measurements recorded by the two accelerometers on that story. Since the RC frame is initially symmetric, averaging the two measurements effectively suppresses the contribution of torsional motion and represents only the translational response. As damage accumulates, however, the symmetry of the frame may be altered, resulting in increased torsional effects in the dynamic response. This damage-induced torsional behavior acts as an additional source of uncertainty in the measured vibration data, especially during testing.

The source domain dataset is generated by assuming a four-story lumped mass model as shown in Figure \ref{fig:experimental_setup} (b). An initial finite element (FE) model of the RC frame is first developed, after which a model updating procedure is performed to minimize the discrepancy between the experimental structure and its corresponding FE model. The updated FE model is subsequently used to generate the labeled source-domain dataset. Model updating is carried out using the modal parameters identified from the experimental RC frame. The natural frequencies and mode shapes of the undamaged structure are identified from the low-amplitude white Gaussian noise (WGN) excitation applied prior to the sequence of ground motion tests using the Enhanced Frequency Domain Decomposition (EFDD) technique. The first three identified modes have frequencies of  8.85 Hz, 27.40 Hz, and 44.85 Hz. The model updating is carried out by minimizing the objective function given as:
\begin{equation}
    L = \sum_{i=1}^{3} \lambda_{f_i} \left ( \frac{f_{i}^{exp}-f_i^{fe}}{f_{i}^{exp}} \right)^2 ~+ ~\sum_{i=1}^{3} \lambda_{ms_i} \left(  \left\lVert \boldsymbol{\phi}^{exp}_i-\boldsymbol{\phi}^{fe}_i \right \rVert_{1} \right)
\end{equation}
where $f^{exp}_i$ and $\boldsymbol{\phi}^{exp}_i$ represent the ith identified frequency and mode shape from the RC frame, and $f^{fe}_i$ and $\boldsymbol{\phi}^{fe}_i$ are the updating parameters and represent the frequency and mode shape obtained using eigenvalue analysis from the finite element model. $\lambda_{f_i}$ and $\lambda_{ms_i}$ are the weights that are assigned to the frequencies and mode shapes. The weighting coefficients are determined through a trial-and-error process, and based on this calibration, weights of 1, 0.2, and 0.05 are assigned to the first, second, and third vibration modes, respectively. The initial values of stiffness for each floor are assumed to be 2 $\times$ 10\textsuperscript{6} N/m. The finite element model parameters are updated by minimizing the objective function using the algorithm implemented through the \texttt{fmincon} function in MATLAB \cite{matlab2024}. The updated stiffness after model updating is obtained as 2.056 MN/m, 1.883 MN/m, 1.909 MN/m, and 1.966 MN/m for the first, second, third, and fourth stories, respectively.

The relative error between the frequencies after model updating is presented in Table \ref{freq_comparison_RC_Frame_1}. Even after updating the parameters of the finite element model, there is significant relative error between the frequencies of the first and third modes. The modal assurance criteria (MAC) is also computed between the modal parameters from the source-domain finite element model and the target-domain RC frame. The MAC values are 1, 0.9994, and 0.9981 for the first, second, third, and fourth stories, respectively, indicating excellent agreement.

\begin{table}[htbp]
\caption{Comparison of frequencies between source and target domains for RC frame}
\label{freq_comparison_RC_Frame_1}
\centering
\begin{tabular}{l cc cc cc}
\toprule
\multirow{2}{*}{Domain} & \multicolumn{2}{c}{First Mode} & \multicolumn{2}{c}{Second Mode} & \multicolumn{2}{c}{Third Mode} \\
\cmidrule(lr){2-3} \cmidrule(lr){4-5} \cmidrule(lr){6-7} 
 & Freq. (Hz) & Error &  Freq. (Hz) & Error &  Freq. (Hz) & Error  \\
\midrule
Source (after model updating)          & 9.44 &  - & 27.19 & -  & 41.24 & -   \\
Target (experimentally identified)         & 8.85 & 6.28\% & 27.40 & 0.76\% & 44.85 & 8.73\%  \\
\bottomrule
\end{tabular}
\end{table}

\begin{figure}
\centering
\includegraphics[width=0.7\textwidth]{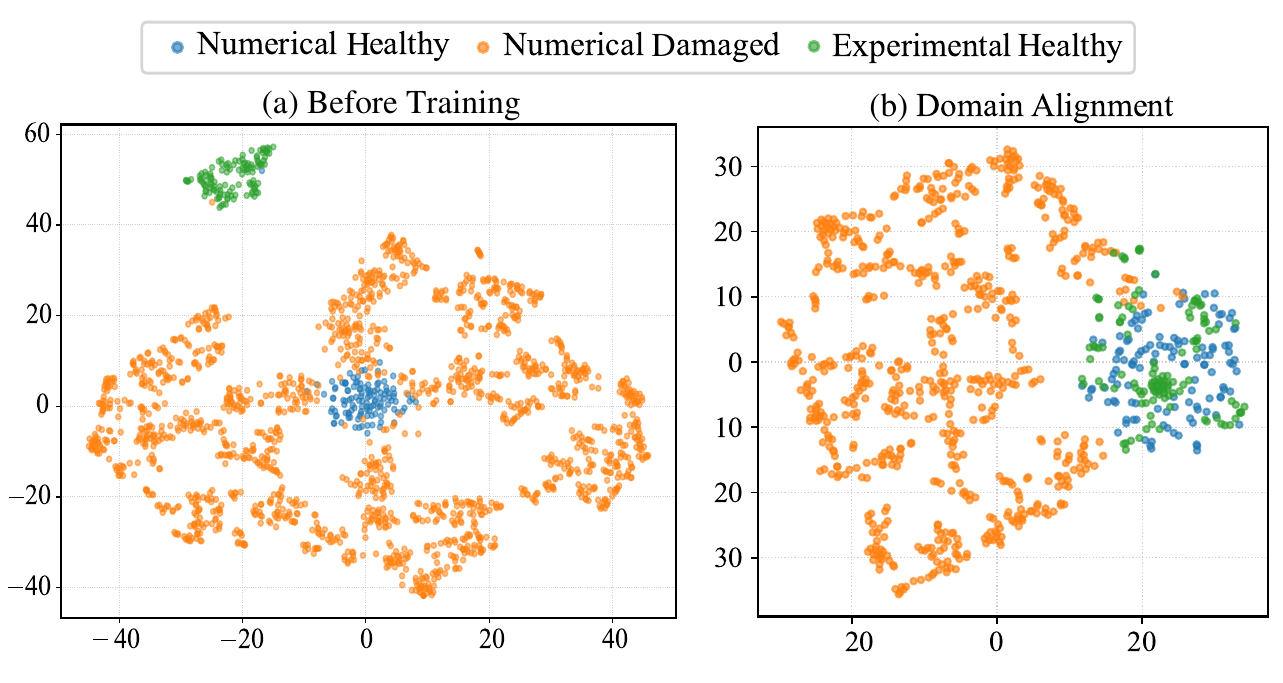}
\caption{The t-SNE visualization of the source and target domains (a) before and (b) after training for RC frame}
\label{fig:domain_alignment_RC_frame}
\end{figure}

The updated finite element (FE) model is subsequently used to generate the labeled source-domain dataset. The finite element model of the frame is subjected to random white noise excitation, and acceleration at each story is generated using the Newmark-$\beta$ method with $ \gamma = 0.5$ and $\beta = 0.25$ at the sampling frequency of 1000 Hz. Rayleigh damping is assumed for the structure, with a 5\% damping ratio specified for the first three vibration modes. To account for measurement uncertainty and introduce variability into the source-domain data, 5\% zero-mean Gaussian white noise is added to the simulated acceleration responses, with the noise level defined relative to the standard deviation of the corresponding acceleration signal. The damage dataset is generated by reducing the stiffness of each floor sequentially, while the mass remains unchanged. The data label for each baseline element is assigned a value of 0, whereas the label for a damaged element is assigned a value of 1. The damage severity is simulated by progressively reducing the depth of the beam cross-section from 8\% to 40\% in increments of 8\%. For scenarios in which damage occurs simultaneously at multiple structural locations, the labeled dataset is generated by assigning combinations of predefined damage severity levels (in multiples of 8\%) to the corresponding damaged locations.

The dynamic responses from both the source and target domains are collected, and the corresponding modal parameters, namely the natural frequencies and mode shapes, are identified using the EFDD technique. For the target domain, the modal parameters for the baseline training dataset are identified by dividing the measured response from the Gaussian white noise excitation into a large number of overlapping windows. For the experimental setup, the response is divided into overlapping windows of 2 s, and two windows are separated by 0.5 s. The modal parameters are identified independently for each window and processed in the same manner as the source-domain data, with all mode shapes normalized to unit norm for every realization. The acceleration responses recorded under the low-amplitude Gaussian white noise excitations applied after each successive scaled ground motion are treated as the target-domain testing dataset. The modal parameters are identified for the testing dataset using the EFDD technique on the complete response. The target-domain testing dataset consists of 33 baseline samples corresponding to the undamaged state of the RC frame before the application of any scaled ground motions. Let's denote them as baseline-test samples. In addition, the testing dataset includes modal parameters identified from the low-amplitude white Gaussian noise (WGN) excitation applied after each scaled ground motion with peak ground accelerations (PGAs) of 0.05$g$, 0.1$g$ to 1.0$g$ (in increments of 0.1$g$), 1.2$g$, and 1.6$g$. Let's denote them by unknown-test samples. Consequently, the testing dataset contains modal parameters representing both baseline and progressively damaged structural states under different excitation intensities.

\subsection{Damage Adaptation Architecture}
The domain adaptation architecture comprises fully connected dense layers in the shared content encoder, private encoder, source decoder, target decoder, localization network, and severity network, following the similar architecture adopted in the numerical illustration. The overall network architecture remains unchanged, with minor modifications to accommodate the experimental data dimensions. The input dimensions of the shared content encoder and private encoder are reduced from 40 to 15, while the output dimensions of both decoders are set to 15. The output dimension of the gating network is also modified to 4. All other architectural details, including the number of layers, activation functions, dropout parameters, and batch normalization scheme, remain identical to those used in the numerical illustration. The network is trained using the PyTorch deep learning framework and is trained for 100 epochs for each member of the ensemble. The optimizer parameters are configured with a learning rate of 0.001 and a weight decay coefficient of 0.0001. The exponential decay coefficients governing the first and second moment estimates, $\beta_1$ and $\beta_2$, are assigned values of 0.9 and 0.999, respectively. A similar training strategy is adopted as in the numerical illustration, and a total of 5 members in the ensemble are trained independently. The input features of both the training and testing datasets are standardized using the mean and standard deviation computed from the undamaged source-domain training data, consistent with the preprocessing procedure adopted in the numerical illustration.

\subsection{Damage Detection Results}

\begin{figure}
\centering
\includegraphics[width=0.85\textwidth]{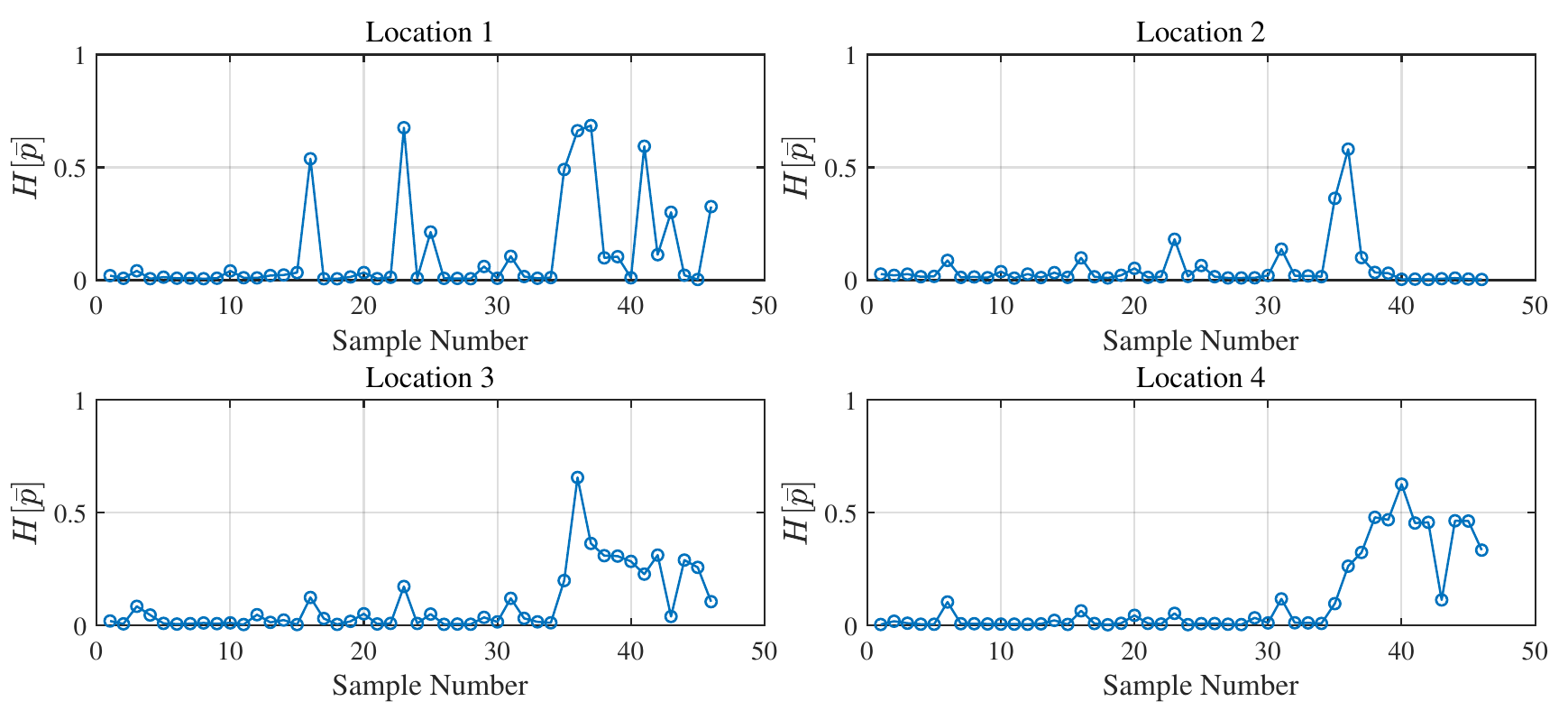}
\caption{The predictive entropy for localization of damage in the RC frame at (a) floor 1, (b) floor 2, (c) floor 3, and (d) floor 4}
\label{fig:entropy_RC_frame}
\end{figure}

The domain alignment process for the RC frame is also illustrated using the t-SNE plot. Figure \ref{fig:domain_alignment_RC_frame} (a) shows that the source domain and target domain datasets are well separated before training, indicating a clear mismatch between the two domains. Figure \ref{fig:domain_alignment_RC_frame} (b) shows that there is a substantial overlap between the features from the baseline samples of the source and target domains, demonstrating that the shared content encoder has learned domain-invariant representations while reducing the domain discrepancy. A similar alignment pattern is consistently observed across all ensemble members, indicating consistent feature alignment during training.

\begin{figure}
\centering
\includegraphics[width=0.7\textwidth]{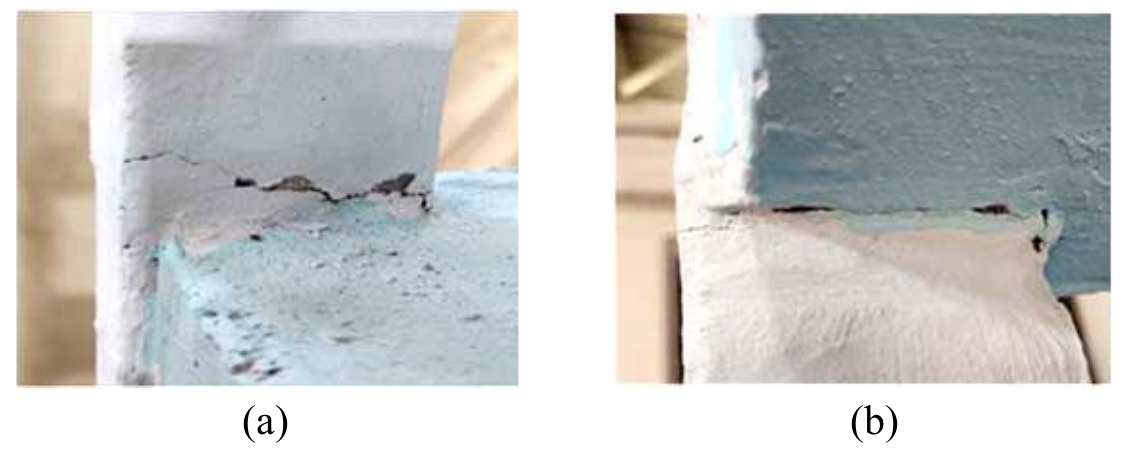}
\caption{Visual observation of damage at (a) floor 3 and (b) floor 4}
\label{fig:damage_RC_frame}
\end{figure}

For the baseline-test samples (first 33 samples), the predicted probability of damage remains consistently low, or conversely, the corresponding probability of the location being baseline is high for the majority of the samples. Consequently, all baseline-test samples are correctly classified across all floors of the RC frame, demonstrating the model's ability to reliably distinguish the undamaged structural state. The predictive Shannon entropy of the ensemble, computed from the mean predicted probabilities for damage localization at each floor, is presented in Figure \ref{fig:entropy_RC_frame}. It is observed that the majority of the baseline-test samples exhibit very low predictive entropy, indicating that the ensemble assigns high confidence to the baseline class. This demonstrates that the proposed framework is able to identify the undamaged structural state with a high degree of certainty across the baseline target-domain samples. 
The RC frame remains in the undamaged state for unknown-test samples when subjected to scaled ground motions with PGAs of 0.05 $g$ and 0.1 $g$, and no damage is predicted at any floor. However, immediately after the 0.1 $g$ excitation, a noticeable increase in the predictive entropy is observed, indicating increased uncertainty in the model's predictions even before visible damage develops. The first damage is detected simultaneously at floors 2 and 3 after the application of a 0.2 $g$ PGA ground motion, with the predicted damage severity remaining relatively low. As the excitation intensity increases, damage is subsequently identified at floor 1 following the 0.3 $g$ PGA ground motion.  The first visible cracks in the RC frame are observed after the application of the 0.4 $g$ PGA ground motion, at the joint between floors 1 and 2. At this stage, the predicted damage severity shows a sharp increase at floors 1, 2, and 3, closely matching the experimentally observed damage pattern. This agreement demonstrates that the proposed framework is able to capture both the onset and progression of structural damage in the target-domain experiment. 

\begin{figure}
\centering
\includegraphics[width=1\textwidth]{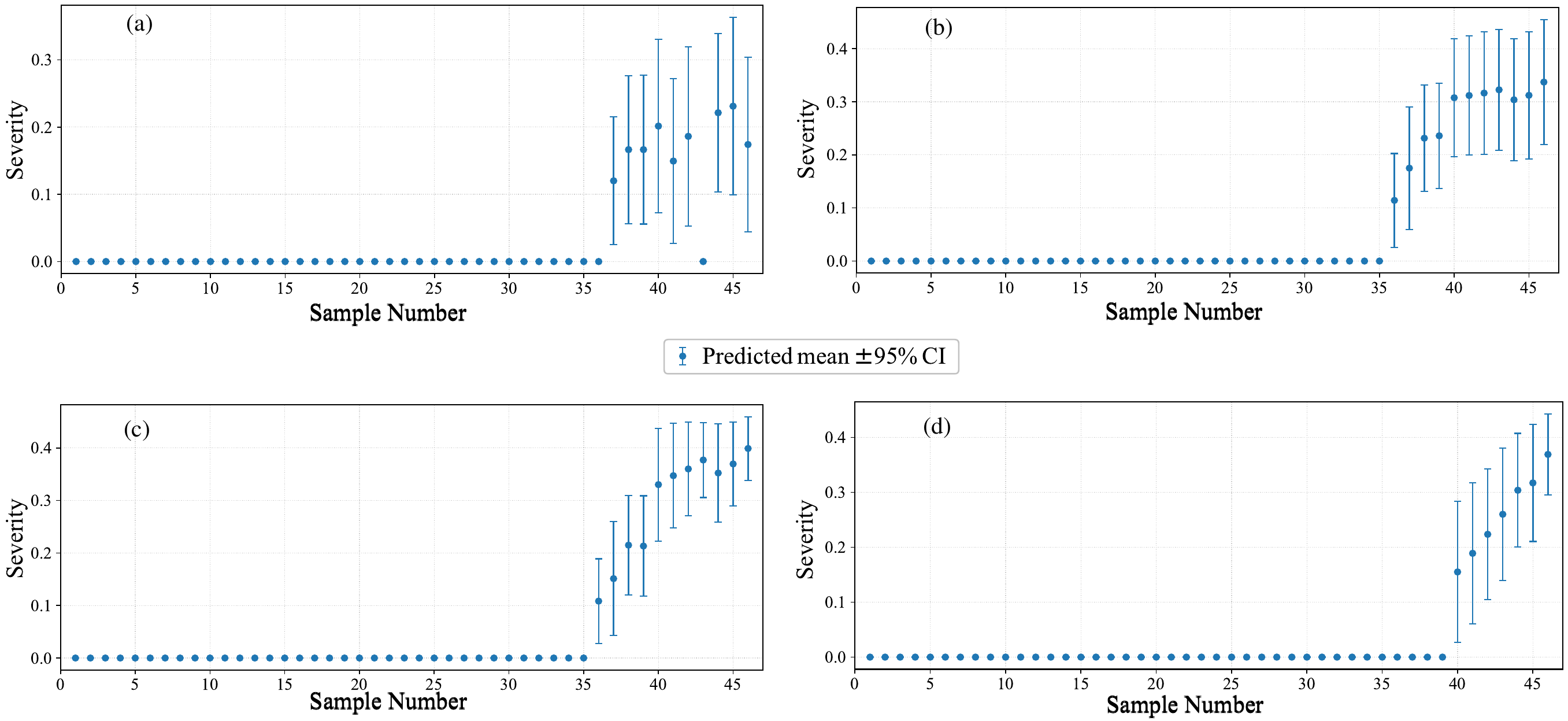}
\caption{The predicted severity and its confidence interval of RC frame at (a) floor 1, (b) floor 2, (c) floor 3, and (d) floor 4}
\label{fig:Severity_RC_frame}
\end{figure}

Damage at the fourth floor is first detected after the application of the 0.6 $g$ PGA ground motion. At this stage, the predicted damage severity also increases noticeably at the remaining floors, indicating further progression of damage throughout the frame. For the unknown-test sample corresponding to the 0.9 $g$ PGA ground motion, another small increase in the predicted damage severity is observed at floors 2, 3, and 4. This increase is consistent with the experimental observations, as visible cracks begin to develop at the joints on the third floor during this excitation level. However, in this particular sample, the model incorrectly identifies the state at the first floor.
The predicted damage severity for the test samples is presented in Figure \ref{fig:Severity_RC_frame}. As the ground motion intensity continues to increase, the predicted severity at the fourth floor increases progressively up to the 1.6 g PGA excitation, which agrees with the experimental observation that clear visible cracks are present at the fourth floor at this stage. 
Figure \ref{fig:entropy_RC_frame} also shows that the predictive entropy gradually increases for the unseen target-domain samples as the RC frame is subjected to successive ground motions with increasing PGAs. This increase in entropy indicates growing uncertainty in the damage localization predictions as the level of structural damage progresses. A likely reason for this behavior is that the damage alters the initially symmetric configuration of the RC frame, introducing torsional effects into its dynamic response. Since the baseline target-domain training data were obtained from an essentially symmetric structure, these damage-induced torsional responses were minimally present during training and therefore represent previously unseen structural behavior. Despite this distribution shift, the proposed framework continues to identify the presence of damage, although with increased predictive uncertainty. The higher entropy suggests that the network recognizes these responses as being outside the distribution of the baseline training data, and appropriately expresses greater uncertainty while still detecting the damaged state.

\begin{figure}
\centering
\includegraphics[width=1\textwidth]{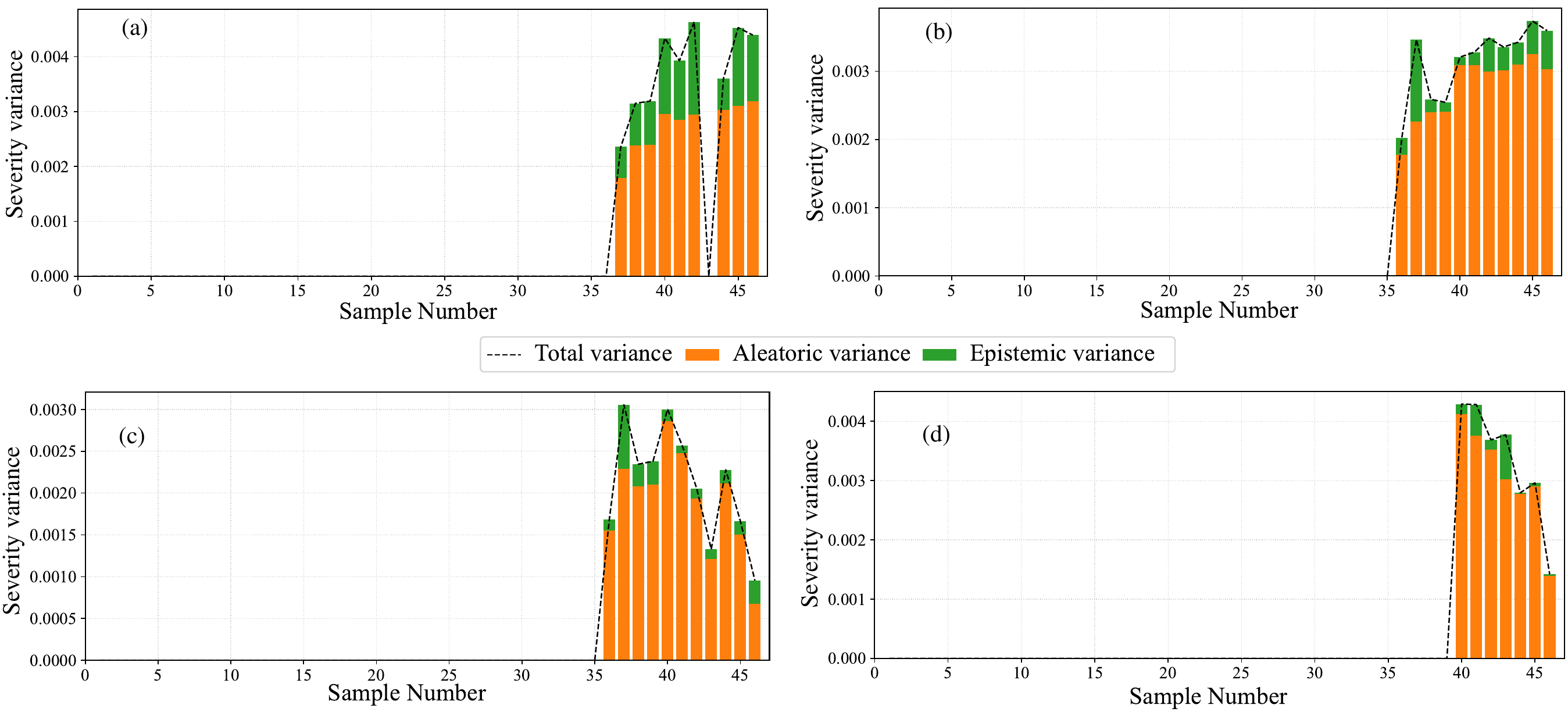}
\caption{Breakdown of predicted severity into its aleatoric and epistemic components of RC frame at (a) floor 1, (b) floor 2, (c) floor 3, and (d) floor 4}
\label{fig:Uncertainty_Severity_RC_frame}
\end{figure}

The total variance is split into the aleatoric and epistemic components as shown in Figure \ref{fig:Uncertainty_Severity_RC_frame}. The total variance is dominated by the aleatoric component, accounting for 88-93\% of the total variance for floors 2, 3, and 4. This is consistent with the numerical illustration, indicating that the ensemble members largely agree in their severity estimates at these locations. Floor 1 departs from this trend, where epistemic uncertainty accounts for 27\% of the total variance, indicating greater disagreement among the ensemble members in estimating the severity of this location.

\section{Conclusions}

This work presents a domain adaptation framework using a partial domain separation network for transferring knowledge from a labeled source domain to a target domain in which only baseline samples are available during training. The updated finite element model is used as the source domain, enabling the generation of a large labeled dataset representing a wide range of damage scenarios. By leveraging this labeled numerical data together with baseline experimental data, the proposed framework learns domain-invariant, damage-sensitive feature representations that can be effectively transferred to previously unseen target-domain conditions. 

The proposed Partial Domain Separation Network employs a shared content encoder to learn feature representations from both the source and target domains. Domain alignment is performed exclusively using the baseline representations from the two domains by minimizing the Multiple Kernel Maximum Mean Discrepancy (MK-MMD), thereby preserving damage-related information while reducing the baseline domain discrepancy. A private encoder, using an orthogonality constraint, encourages the shared and private latent representations of the target domain to capture complementary information, allowing environmental and operational variability to be separated from damage-sensitive features. The resulting shared representations are subsequently used by the classification and regression heads using a heteroscedastic Gaussian regression to learn damage localization and damage severity estimation, respectively.
An ensemble of members is trained together to improve predictive accuracy and robustness compared to a single member. 

A numerical illustration is conducted on a bridge deck subjected to moving loads under different temperatures, varying boundary conditions, material and geometric errors, road roughness, and vehicle properties. The results demonstrate that the framework consistently identifies the location of damage, as reflected by the high precision, recall, and F1-scores (mostly greater than 0.9), while also estimating its severity. Although the predicted severity is slightly underestimated, it remains within the confidence interval defined using its standard deviation. The uncertainty analysis shows that the total predictive variance is predominantly attributed to the aleatoric component, while the epistemic component remains relatively small. This indicates that the ensemble members produce largely consistent severity estimates, with most of the predictive uncertainty arising from the inherent variability and noise in the data rather than from disagreement among the models. 

The framework is then applied to damage detection in an RC frame subjected to a series of ground motions with increasing PGA. The method clearly identifies the presence of damage after the 0.2$g$ PGA ground motion at multiple locations, and the predicted severity shows an increasing trend with increasing ground motion intensity. The previously unseen torsional effects increase the uncertainty in the predicted damage locations; however, the proposed method continues to identify the presence of damage. Overall, the classification and regression results highlight the effectiveness of the proposed domain adaptation framework in bridging the gap between the labeled source domain and the target domain with healthy-only training data. Despite the absence of labeled damaged samples in the target domain, the learned domain-invariant representations generalize effectively to previously unseen target-domain data.

\section{Acknowledgment}
Financial support for this work has been provided by the Science and Engineering Research Board (SERB, DST, India), under grant number CRG/2023/007364. The financial support is gratefully acknowledged.

\appendix 

\section{Finite element formulation of a simply supported bridge deck subjected to moving loads} \label{appendix_A}

Let $m_v^i$, $k_v^i$, and $c_v^i$ denote the $i$th vehicle mass, stiffness, and damping, and $r(x)$ denotes the road roughness, as shown in Figure \ref{fig:real_structure_numerical}.
Each beam element possesses four degrees of freedom, comprising the transverse displacement and rotation at its two end nodes. This finite element formulation is used to simulate the dynamic interaction between the moving vehicle and the bridge. In this model, it is assumed that the vehicles are always in contact with the road surface. The equation of motion for the beam element $e$ and the $i$th spring-mass vehicle model is given as \cite{yang2018damping}:
\begin{equation}
\label{eq_motion_1_VBI}
    \mathbf{m}_b^e \ddot{\mathbf{u}}^e_b +  \mathbf{c}_b^e \dot{\mathbf{u}}^e_b +  \mathbf{k}_b^e {\mathbf{u}}^e_b = f_c^i \mathbf{N}_c^e
\end{equation}
\begin{equation}
\label{eq_motion_2_VBI}
    m_v^i \ddot{{u}}^i_v + c_v^i \frac{d}{dt} \left( u_v^i - (\mathbf{N}^e_c)^T \mathbf{u}^e_b-r_c \right) + k_v^i \left( u_v^i - (\mathbf{N}^e_c)^T \mathbf{u}^e_b - r_c  \right) = 0
\end{equation}
where $u_v^i$, $\dot{u}_v^i$, and $\ddot{u}_v^i$ represent the displacement, velocity, and acceleration of the $i$th vehicle, and $\mathbf{u}_b^e$, $\dot{\mathbf{u}}_b^e$, and $\ddot{\mathbf{u}}_b^e$ represent the displacement, velocity, and acceleration for the beam element. $r_c$ represents the road roughness at the contact point $x_c$ between vehicle and road surface ($r_c = r(x=x_c)$). $\mathbf{N}^e_c$ is the shape function for the beam element $e$, which is expressed using the cubic Hermite polynomial, evaluated at the contact point $x_c$. The shape function $\mathbf{N}^e(x)$ is given as:
\begin{equation}
    \mathbf{N}^e(x) = \left[ 1 - 3\frac{x^2}{L^2} + 2 \frac{x^3}{L^3}, ~ x-2\frac{x^2}{L}, ~3\frac{x^2}{L^2}-2\frac{x^3}{L^3}, ~\frac{x^3}{L^2}-\frac{x^2}{L}            \right]^T
\end{equation}
$f_c^i$ is the contact force between the bridge and vehicle and is obtained as:
\begin{equation}
    f^c_i = -m_v^ig + c_v^i\frac{d}{dt} \left( u_v^i - (\mathbf{N}^e_c)^T \mathbf{u}^e_b-r_c \right)  k_v^i + \left( u_v^i - (\mathbf{N}^e_c)^T \mathbf{u}^e_b - r_c \right)
\end{equation}
The equation of motion for the vehicle-bridge interaction element is obtained by combining \ref{eq_motion_1_VBI} and \ref{eq_motion_2_VBI}:

\begin{equation}
\begin{aligned}
    & \quad \quad  \quad \quad  \quad \quad \begin{bmatrix} m_v^i & 0 \\ 0 & \mathbf{m}_b^e \end{bmatrix}
    \begin{Bmatrix} \ddot{u}_v^i \\ \ddot{\mathbf{u}}_b^e \end{Bmatrix}
    +
    \begin{bmatrix} 
    c_v^i & -c_v^i\left(\mathbf{N}_c^e\right)^T \\ 
    -c_v^i \mathbf{N}_c^e & \mathbf{c}_b^e  +c_v^i\left(\mathbf{N}_c^e\right)\left(\mathbf{N}_c^e\right)^T 
    \end{bmatrix}
    \begin{Bmatrix} \dot{u}_v^i \\ \dot{\mathbf{u}}_b^e \end{Bmatrix}
    + \\ 
    &  \quad \quad \begin{bmatrix} 
    k_v^i & -c_v^i v_i\left(\mathbf{N}_c^e\right)'~^T - k_v^i\left(\mathbf{N}_c^e\right)^T \\[6pt] 
    -k_v^i \mathbf{N}_c^e & \mathbf{k}_b^e + c_v^i v_i \left(\mathbf{N}_c^e\right)\left(\mathbf{N}_c^e\right)'~^T + k_v^i\left(\mathbf{N}_c^e\right)\left(\mathbf{N}_c^e\right)^T 
    \end{bmatrix}
    \begin{Bmatrix} u_v^i \\ \mathbf{u}_b^e \end{Bmatrix}
    =
    \begin{Bmatrix} 
    c_v^i v_i r_c' + k_v^i r_c \\[6pt] 
    -c_v^i v_i r_c' \mathbf{N}_c^e - k_v^i r_c \mathbf{N}_c^e - m_v^i g \mathbf{N}_c^e 
    \end{Bmatrix}
\end{aligned}
\end{equation}
where $(\mathbf{N}_c^e)'~^T$ and $r'_c$ represent the differentiation of the shape function and surface roughness with respect to $x$. For multiple vehicles passing over the beam, the equation of motion is globalized as follows:

\begin{equation}
\begin{aligned}
& \quad \quad  \quad \quad  \quad \quad \begin{bmatrix} \mathbf{M}_v & 0 \\ 0 & \mathbf{M}_b \end{bmatrix}
\begin{Bmatrix} \ddot{\mathbf{u}}_v \\ \ddot{\mathbf{u}}_b \end{Bmatrix}
+
\begin{bmatrix} 
\mathbf{C}_v & -\mathbf{C}_v\left(\mathbf{N}^G\right)^T \\ 
-\mathbf{C}_v \mathbf{N}^G & \mathbf{C}_b + \mathbf{N}^G \mathbf{C}_v \left(\mathbf{N}^G\right)^T 
\end{bmatrix}
\begin{Bmatrix} \dot{\mathbf{u}}_v \\ \dot{\mathbf{u}}_b \end{Bmatrix}
+\\
&\begin{bmatrix} 
\mathbf{K}_v & -\mathbf{C}_v \mathbf{v}\left(\mathbf{N}^G\right)^{\prime T} - \mathbf{K}_v\left(\mathbf{N}^G\right)^T \\[6pt] 
-\mathbf{K}_v \mathbf{N}^G & \mathbf{K}_b + \mathbf{N}^G \mathbf{C}_v \mathbf{v} \left(\mathbf{N}^G\right)^{\prime T} + \mathbf{N}^G \mathbf{K}_v \left(\mathbf{N}^G\right)^T 
\end{bmatrix}
\begin{Bmatrix} \mathbf{u}_v \\ \mathbf{u}_b \end{Bmatrix}
=
\begin{Bmatrix} 
\mathbf{C}_v \mathbf{v} \left(\mathbf{r}^G\right)^{\prime} + \mathbf{K}_v \mathbf{r}^G \\[6pt] 
-\mathbf{N}^G \mathbf{C}_v \mathbf{v} \left(\mathbf{r}^G\right)^{\prime} - \mathbf{N}^G \mathbf{K}_v \mathbf{r}^G - \mathbf{N}^G \mathbf{v} \mathbf{g} 
\end{Bmatrix}
\end{aligned}
\end{equation}
where $\mathbf{M}_b$, $\mathbf{C}_b$, and $\mathbf{K}_b$ denote the global mass, damping, and stiffness matrices of the beam, respectively, and the vectors $\ddot{\mathbf{u}}_b$, $\dot{\mathbf{u}}_b$, and $\mathbf{u}_b$ represent the acceleration, velocity, and displacement of all active degrees of freedom of the beam.
Similarly, $\mathbf{M}_v$, $\mathbf{C}_v$, and $\mathbf{K}_v$ are the diagonal mass, damping, and stiffness matrices of the vehicle system, each of size $n_v \times n_v$, where $n_v$ denotes the number of vehicles. The matrix $\mathbf{v}$ contains the velocities of all vehicles stored diagonally in the matrix.
The vector $\mathbf{g}$ is an $n_v \times 1$ vector whose entries are equal to the acceleration due to gravity. The vector $\mathbf{r}^{G}$ contains the values of road roughness evaluated at the vehicle--bridge contact points. Finally, $\mathbf{N}^{G}$ is the shape-function matrix evaluated at the instantaneous contact locations of all vehicles on the bridge at time $t$, and is defined as follows:
\begin{equation}
    \mathbf{N}^G = [\mathbf{N}^1_c(t), \mathbf{N}^2_c(t), \cdots,\mathbf{N}_c^{n_v}(t)]
\end{equation}
where $N_c^j(t)$ denotes the value of the shape function at the contact point between the $i$th vehicle and the beam at time~$t$.



\printcredits

\bibliographystyle{model1-num-names}

\bibliography{cas-refs}


\end{document}